%% file: main.tex
\documentclass[11pt]{article}
\usepackage[margin=1in]{geometry}
\usepackage{amsmath,amssymb,amsthm,graphicx,booktabs,natbib,hyperref,xcolor}
\newtheorem{proposition}{Proposition}
\title{\textbf{The Fidelity--Resolution Principle}\\[2pt]
\large When Fine-Grained Credit Helps or Hurts Reinforcement Learning}
\author{
\begin{tabular}{cc}
Giuseppe Ettorre & Cosimo Galeone \\
\texttt{ge@alomana.com} & \texttt{cosimo.galeone@alomana.com} \\[2pt]
Anna Ettorre & Minsu Park \\
\texttt{anna.ettorre@alomana.com} & \texttt{minsu.park@alomana.com} \\[2pt]
\multicolumn{2}{c}{Daniele Ligorio} \\
\multicolumn{2}{c}{\texttt{dl@alomana.com}} \\[4pt]
\multicolumn{2}{c}{Alomana, Grottaglie, Italy}
\end{tabular}}
\date{}
\begin{document}\maketitle

\begin{abstract}
\input{abstract_body}
\end{abstract}

\section{Introduction}\label{sec:intro}
\input{sec1_intro}

\section{Why finer credit can be worse}\label{sec:theory}

Localized credit replaces one advantage per trajectory with one per step. When the
step values are exact this is variance reduction and is well understood. Our
starting observation is that the failure mode is not symmetric with the success
mode: an estimator can leave the trajectory total untouched and still make
learning worse.

\begin{proposition}[Matched totals do not imply matched policy gradients]
\label{prop:1}
Let $\hat V = V + \varepsilon$. For a trajectory $s_0\ldots s_T$ the localized
advantages $\delta_t = r_t + \hat V(s_{t+1}) - \hat V(s_t)$ telescope to
$\sum_t \delta_t = R - \hat V(s_0)$ (taking $\hat V=0$ at terminal states), so every interior error $\varepsilon(s_t)$
appears twice with opposite sign and cancels exactly from the total. The policy
gradient, however, weights each term by a different score vector,
$g = \sum_t \delta_t \nabla\!\log\pi(a_t|s_t)$, and its error is
\[
\Delta g \;=\; \mathbb{E}\Bigl[\textstyle\sum_t \nabla\!\log\pi(a_t|s_t)
\bigl(\varepsilon(s_{t+1}) - \varepsilon(s_t)\bigr)\Bigr].
\]
The $-\varepsilon(s_t)$ term is a state-dependent baseline and vanishes in
expectation. The $+\varepsilon(s_{t+1})$ term need not, because $s_{t+1}$ depends
on $a_t$. Hence value-estimation error that cancels exactly in the trajectory
return is converted into \emph{score-weighted gradient distortion}, which may
appear as bias, as variance, or as both.
\end{proposition}

\paragraph{Which of the two, measured.} Proposition~\ref{prop:1} does not say which
term dominates, and we do not assume it. Because the dynamics are known, the true
policy gradient $g^\star$ is computable exactly by dynamic programming, and
$\mathbb{E}[\hat g]$ to arbitrary precision by averaging. Table~\ref{tab:graddiag}
reports, per fidelity level in two worlds and at one fixed policy (3{,}000 batches
for the i.i.d.\ rows; 20 draws of $1{,}500$ batches for the frozen rows): a
\emph{split-sample} estimate of the squared bias,
$\langle\bar g_A-g^\star,\ \bar g_B-g^\star\rangle/\|g^\star\|^2$ over random
halves $A,B$, which is unbiased and may be negative when the true bias is zero;
the alignment $\cos(\mathbb{E}[\hat g],g^\star)$; and the normalised dispersion
$\mathrm{sd}(\hat g)/\|g^\star\|$.

\textbf{The answer depends on a property of the value error that is easy to leave
implicit: whether it persists across iterations.} Our synthetic ladder adds
$\varepsilon$ as a fixed function of state \emph{within} an iteration. If
$\varepsilon$ is additionally redrawn \emph{between} iterations, it is zero-mean
and independent of the policy, so the offending term factorises,
$\mathbb{E}[\sum_t \nabla\!\log\pi(a_t|s_t)\,\varepsilon(s_{t+1})]
= \sum_s \mathbb{E}[\nabla\!\log\pi \cdot \mathbf{1}\{s_{t+1}=s\}]\,
\mathbb{E}[\varepsilon(s)] = 0$, and the bias of Proposition~\ref{prop:1} is
\emph{exactly zero by construction}. A null in that regime is an identity, not a
measurement. We expect a learned critic's error to be closer to the other kind:
a function of state that over-values the same states from one iteration to the
next and does not average away over training. This is an assumption, not a
measurement --- a critic refit every iteration changes its error, and we do not
measure how persistent a real critic's error is. We therefore measure both regimes at matched marginal noise
--- i.i.d.\ $\varepsilon$ redrawn each iteration, and frozen $\varepsilon$ drawn
once per run --- so that the contrast isolates persistence alone.

\textbf{Persistence does not add error; it changes what the error does.} This is
the central point and it is easy to overstate, so we state the arithmetic first.
Writing $\mathcal{E}$ for the total normalised error of one update, the law of
total variance over the draw of $\varepsilon$ gives
\[
\underbrace{\mathrm{sd}_{\mathrm{iid}}^2}_{\text{all variance}}
\;=\;
\underbrace{\mathrm{sd}_{\mathrm{frozen}}^2}_{\text{within a draw}}
\;+\;
\underbrace{\widehat{\|b\|^2}_{\mathrm{frozen}}}_{\text{between draws}} ,
\]
and Table~\ref{tab:graddiag} satisfies it at every rung in both worlds to within
$3\%$ on the standard-deviation scale ($5\%$ on the variance scale): at $\rho_{\Delta V}=0.05$, $\sqrt{13.21^2+17.79}=13.86$ against a
measured $13.89$, and $\sqrt{8.43^2+11.25}=9.07$ against $9.20$. \textbf{The
error per update is the same size in both regimes.} What changes is its
disposition: under resampling it is a variance term that averages away over the
course of training, and under persistence the same quantity becomes a fixed
offset that, if its direction stays stable as the policy changes, accumulates
across the updates of a run. The diagnostic is taken at a single policy, so that
stability is inferred, not tracked.

We are therefore careful not to claim a new error channel appears. Conditional on
a draw of $\varepsilon$, the update is biased in \emph{both} regimes --- our
$\varepsilon$ is a fixed function of state within an iteration either way. The
statement ``i.i.d.\ error cannot bias the gradient'' is true only after
marginalising over $\varepsilon$, which is a statement about an average over
critics the practitioner never trains. One critic is drawn, and it is kept.

Three results follow, all at the one policy the diagnostic uses.
\textbf{(i)} Marginalised over $\varepsilon$, the
split-sample squared-bias estimate for localized credit is indistinguishable from
zero at every fidelity level in both worlds --- every 95\% interval contains zero,
the widest being $[-0.018,+0.029]$ and $[-0.015,+0.013]$ at
$\rho_{\Delta V}=0.05$ (Appendix~\ref{app:methods}); the point estimate is negative in one world,
as the factorisation above requires. Conditioned on a single draw, the same experiment
gives $17.8$ and $11.3$ times $\|g^\star\|^2$ at $\rho_{\Delta V}=0.05$, i.e.\
$\|b\|$ of $4.2$ and $3.4$ times $\|g^\star\|$. The two numbers describe the same
error. \textbf{(ii)} Gradient \emph{direction} separates the regimes in the way
that matters for training. Marginalised, $\cos$ remains above $0.97$ even at
$\rho_{\Delta V}=0.05$; for a single realised critic it is $0.20\pm0.24$ and
$0.33\pm0.20$ across draws, and individual draws are \emph{negative} (minimum
$-0.26$ and $-0.17$). A particular critic --- the one a practitioner actually
has --- can point the expected update away from the true gradient for the whole
run. \textbf{(iii)} Dispersion grows by more than an order of magnitude across
the fidelity range and is almost unaffected by persistence ($13.2$ vs $13.9$, and
$8.4$ vs $9.2$ at $\rho_{\Delta V}=0.05$), which is the identity above seen from
the other side.

The useful statement is therefore not that persistence opens a bias channel, but
that \textbf{persistence converts a term that averages out across updates into
one that accumulates}. The quantity of error is a property of the fidelity; its
disposition is a property of the shape. To the extent a learned critic's error
persists --- assumed here, not measured --- the conditional column is the one that speaks to practice.
Table~\ref{tab:graddiag} covers two of the eight worlds; we do not claim the
decomposition is identical in the remaining six.

\paragraph{Persistence is the first of two shape properties, not the only one.}
Persistence is a statement about the error over \emph{time}. The same question can
be asked about the error over \emph{states}, and it has a sharper answer. Write
the value error as
\[
\varepsilon[t,s] \;=\; \sigma\bigl(\sqrt{\kappa}\,z_{\mathrm{class}}[c(s)]
\;+\; \sqrt{1-\kappa}\,z_{\mathrm{cell}}[t,s]\bigr),
\]
with $c(s)$ the bisimulation class of $s$. The two components are indexed
differently and deliberately so: the class term depends on the state's class
alone and is therefore constant in time, which is the property we expect, but have not measured, in a generalising
value model's error, while the idiosyncratic term is drawn per
(time, state) cell. Under the frozen regime both are drawn once per run and held
for all 100 iterations, so $\varepsilon$ is a fixed function of the
(time, state) cell rather than of the state alone --- the right object for a
finite-horizon problem, where the value being estimated is itself
time-dependent, and the reading under which ``a fixed function of state''
should be understood throughout this paper. At $\kappa=0$ the critic is wrong at
each state and time independently. As $\kappa\to1$ it mis-values an entire family of
equivalent states together, which is what we expect of a learned value model:
it generalises, so its mistakes plausibly generalise with it. That is an
argument, not a measurement; Section~\ref{sec:criticshape} could not place a real
critic on this axis.

This is not merely correlation. The class term cancels \emph{exactly} on a
within-class transition, so raising $\kappa$ moves error off the steps that stay
inside a class and onto the steps that leave one --- and those are the steps that
represent progress. In the environments used here only $22$--$31\%$ of visited
transitions cross a class boundary (mean $26\%$), so at equal $\rho_{\Delta V}$
the structured error is concentrated on exactly the transitions localized credit
exists to score, by a factor approaching $1/0.26 \approx 3.8$ as
$\kappa \to 1$. Section~\ref{sec:frontier} measures what that costs, and
it costs more than the fidelity number can express.

\paragraph{Holding fidelity fixed requires abandoning the variance formula.} The
calibration used for $\kappa=0$ solves $\rho$ from variances alone, which assumes
the residual is independent of $\delta$. Structured error violates that: the
transitions carrying error are also the ones with large $|\delta|$. Calibrating
$\kappa>0$ that way runs a rung at a fidelity it never occupies --- realised
$\rho_{\Delta V}=0.42$ at a $0.20$ target. We therefore solve
$\mathrm{corr}(\delta+\sigma u,\delta)=\rho$ exactly at each iteration for
$\kappa>0$, falling back to the variance formula when that solve degenerates,
while $\kappa=0$ keeps the variance formula; the arms therefore also differ in
calibration procedure, not only in error structure. Realised
fidelities are reported alongside every result so the comparison can be audited at
matched \emph{realised} fidelity rather than matched labels.

\paragraph{The broadcast control's ``bias'' is almost entirely a rescaling.} The
total-matched broadcast arm, used in Section~\ref{sec:frontier} as a mechanistic
control, has a split-sample squared bias of $0.867$ and $0.859$ of
$\|g^\star\|^2$. Reported alone that looks disqualifying, but it is misleading. Solving for
$\mathbb{E}[\hat g]$ from the squared bias and the cosine together gives
$\mathbb{E}[\hat g] = 0.069\,g^\star$ and $0.073\,g^\star$ in the two worlds,
with components orthogonal to $g^\star$ of only $0.0069$ and $0.0095$ of
$\|g^\star\|$. \textbf{Over $99\%$ of the bias is a scalar shrinkage}, caused by
the $1/T_i$ normalisation that equalises per-episode totals, and a per-arm
learning-rate sweep --- which this paper runs --- absorbs a scalar on the
gradient. The directional error, which a learning rate cannot absorb, is under
$1\%$ of $\|g^\star\|$.

We therefore report the orthogonal component rather than $\|b\|$ for this arm,
and we do not treat it as a compromised comparator. It does modify the objective
by reweighting episodes by inverse length, which is a real caveat about what it
measures; it is not a gradient pointing somewhere else. The paper's primary
comparator remains critic-free outcome-level training, for the separate reason
that it is the practical alternative a team would actually keep.

\paragraph{Relation to bias bounds.} \citet{vpr} bound gradient \emph{bias} by the
rate at which a process verifier disagrees with an oracle,
$\|\hat g - g^\star\| \le G\bar\varepsilon$, with no horizon-dependent
amplification for their per-turn objective under a fixed state distribution
(their appendix notes that for an unnormalised sum over timesteps the bound may
acquire a horizon factor).
Proposition~\ref{prop:1} concerns a different quantity: the estimators compared
here preserve the trajectory total exactly, yet still distort the gradient; we
measure below whether that distortion appears as bias or as variance. \citet{ssvpo} approach the same quantity
from the other side, choosing a baseline that is variance-minimal among those
independent of the insertion action. Classical treatments of policy-gradient
variance are given by \citet{williams1992reinforce}, \citet{sutton2000policygradient}
and \citet{greensmith2004variance}; \citet{tucker2018mirage} show that
learned action-dependent baselines may fail to deliver their expected variance
reduction over state-dependent ones, and
\citet{schulman2016gae} formalise the bias--variance trade-off of temporally
localized advantage estimation.

\paragraph{Scope: finite-budget dynamics only.} With $\varepsilon$ a fixed
function of state, the difference $\varepsilon(s_{t+1})-\varepsilon(s_t)$ has the
form of a potential-based shaping term \citep{ng1999policy}. That theorem concerns
optimising the corresponding \emph{shaped return}; our actor instead uses the
approximate one-step $\hat\delta_t$ directly as a policy-gradient weight, and
Proposition~\ref{prop:1} shows this update need not be an unbiased estimate of any
such objective. We therefore make no claim about asymptotic fixed points under
approximate localized updates. \textbf{Throughout, \emph{harmful} refers to
finite-budget learning dynamics} --- worse learning-curve area over a fixed
number of training iterations in the controlled MDPs of
Sections~\ref{sec:theory}--\ref{sec:frontier}, and at a fixed total interaction
budget in the stochastic regime of Sections~\ref{sec:horizon}--\ref{sec:cost}
(Appendix~\ref{app:setup}) --- and every result is reported on that basis. The
appendix also re-scores the frontier and comparator ladders at a common
interaction budget; one result, the harm against same-objective coarse credit at
$\rho_{\Delta V}=0.05$, does not survive that re-scoring robustly.

\paragraph{Empirical corroboration.} Restoring the true $V(s_0)$ while leaving
every interior value noisy changes nothing, so the collapse is driven by interior
errors and not by the shared baseline. At $\rho_{\Delta V}=0.6$ and $0.4$, six
worlds, $100$ paired seeds with the learning rate selected per cell on a
disjoint block of $20$ seeds from a nine-point grid (the eight values of
Appendix~\ref{app:setup} plus $11{,}468.8$), under i.i.d.\ rather than
frozen error and with the error kept off terminal and truncation cells
(Appendix~\ref{app:setup}), the paired exact-minus-noisy difference in AUC is
$+0.0016$ $[-0.0012,+0.0052]$ and $+0.0088$ $[-0.0164,+0.0344]$ (percentile
bootstrap over the six per-world means, $20{,}000$ resamples) --- both intervals
contain zero, and at $\rho_{\Delta V}=0.6$ no world moves by more than $0.0091$.
The same comparison at $\rho_{\Delta V}=0.05$ is exactly
null (paired difference $+0.0000$), but
uninformative: localized credit has collapsed to an absolute AUC of $-0.003$
there, against $0.50$--$0.88$ for critic-free training, so neither condition has
room to differ. That is why the test is sited in the intermediate regime.

\begin{figure}[t]\centering
\includegraphics[width=\textwidth]{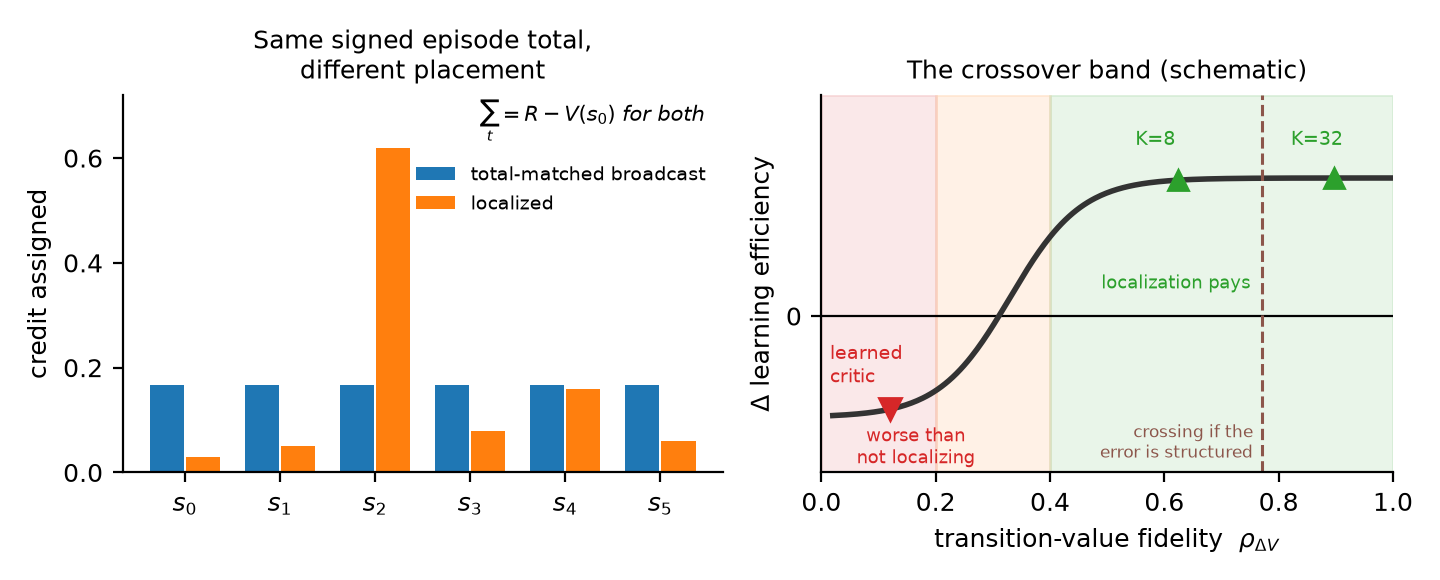}
\caption{\textbf{Left:} the total-matched broadcast control and localized credit
share the same signed per-episode total. This isolates placement but does not
preserve the gradient objective --- the control reweights episodes by inverse
length, and its bias is almost entirely a scalar shrinkage of the gradient that a
per-arm learning rate absorbs (Table~\ref{tab:graddiag}); the paper's primary
comparator is critic-free outcome-level training. \textbf{Right:} the crossover band (schematic: only the sign of the
vertical axis is meant), with estimator operating points. The marked points are the attenuation-corrected
Pearson values the axis is calibrated in (critic $0.120$, $K{=}8$ $0.624$,
$K{=}32$ $0.896$; Table~\ref{tab:metrics}); the dashed line is the structured
crossing ($0.77$), which only $K{=}32$ clears. The band is measured in the tabular
worlds; placing the critic against it assumes that it transfers, which is not
tested.}\label{fig:concept}
\end{figure}

\input{tab_graddiag}

\section{The controlled fidelity frontier}\label{sec:frontier}
\input{sec3_frontier}
\input{tab_resolution}

\input{tab_metrics}
\input{tab_accounting}

\section{Absolute versus transition-value accuracy}\label{sec:deltav}
\input{sec4_deltav}

\section{Credit ambiguity and horizon}\label{sec:horizon}
\input{sec5_horizon}

\section{Fidelity versus estimation cost}\label{sec:cost}
\input{sec6_cost}

\section{Implications for long-horizon agent RL}\label{sec:implications}
\input{sec7_implications}

\section{Limitations}\label{sec:limits}
\input{sec8_limitations}

\section{Related work}\label{sec:related}
\input{sec9_related}

\section*{Code and data availability}
The code, the result files from which every reported number is computed, and the
critic data are available from the authors on request.

\bibliographystyle{plainnat}
\bibliography{references}
\appendix
\section{Experimental setup}\label{app:setup}
\input{appendix_setup}

\section{Method notes and corrections}\label{app:methods}
\input{appendix_methods}
\end{document}

%% file: abstract_body.tex
Reinforcement learning for reasoning models and agents increasingly places credit
at fine temporal resolution, on the assumption that denser feedback learns faster.
We show this holds only when the value estimator is accurate at the resolution
where credit is placed, and that ``accurate enough'' is not a threshold on
accuracy: the same correlation between estimated and true transition values admits
errors of very different \emph{shapes}, and the shape decides whether denser credit
helps or hurts.

In controlled Markov decision processes, localized credit exhibits a sign reversal
as transition-value fidelity $\rho_{\Delta V}$ falls, becoming significantly worse
than critic-free outcome-level training in $8$ of $8$ environments at
$\rho_{\Delta V}=0.05$. Where that reversal sits is not a constant. Two properties
of the error move it, and neither is visible in a correlation coefficient.
\textbf{Persistence:} an error frozen for the run --- which we take to be closer
to a learned critic's error, an assumption we do not measure --- has the same
per-update magnitude as a resampled one, but does not average away: at
$\rho_{\Delta V}=0.05$, in an exact-gradient diagnostic at one fixed policy in two
of the eight environments, it is an offset worth $3.4$--$4.2$ times $\|g^\star\|$
that drops gradient alignment from $\cos>0.97$ to $0.20$--$0.33$.
\textbf{Structure:} error shared across states the estimator treats alike is
significantly worse in $8$ of $8$ environments at matched fidelity, and doubles the
fidelity fine-grained credit must reach before it pays for itself, from
$\rho_{\Delta V}\approx0.39$ to $0.77$ --- established \emph{in these environments},
where the partition the error is shared over is also the one the policy is
parameterised over, a confound we bound but cannot remove.

\textbf{Resolution is a dial, not a choice between two methods:} at $\gamma=1$ the
two placements are generalised advantage estimation at $\lambda=0$ and $\lambda=1$.
Sweeping $\lambda$ makes the claim falsifiable, and it survives --- the best
$\lambda$ moves toward coarse credit as fidelity falls, in $8$ of $8$ environments.
At $\rho_{\Delta V}\ge0.4$ the optimum is interior and the coarse endpoint
$\lambda=1$ loses to it in every environment; at $\rho_{\Delta V}\le0.2$ the
optimum reaches $\lambda=1$, and even that does not beat critic-free training (tied
at $0.2$, worse by $0.48$ at $0.05$). The response to a weak critic is therefore to
shorten the horizon over which its interior is trusted while its fidelity is
high, and below the crossover to use coarse credit or no critic.

On mathematical reasoning, an independently evaluated critic reaches a moderate
state-value correlation ($\rho(V)=0.52$, pooled across problems) but only
$\rho_{\Delta V}=0.106$ (95\% CI $[-0.004,+0.213]$) on transition values, a point
estimate below the crossover range observed in the tabular worlds, whose interval
overlaps its lower edge.
Monte-Carlo branch estimates on the same prefixes clear the crossover band measured
with unstructured error, though only $K=32$ would clear the structured crossing. In
separate stochastic tabular worlds, broad Monte-Carlo branching costs
$3.2$--$29.7\times$ more environment interactions than critic-free training to
reach the same target (averaged over cells at each horizon; $2.3$--$54.2\times$
per cell).

Credit resolution should not exceed the fidelity the estimator can support at that
resolution. That admissible resolution is a property of the estimator's error
\emph{shape} and of the comparator in use, not a universal constant, and it is not
recoverable from how accurate the estimator is: two estimators of equal accuracy
can sit on opposite sides of it.

%% file: sec1_intro.tex
Dense, accurate credit is extremely valuable. With idealized dense reward,
\citet{demystifying} lifts an AIME problem from ~10\% under
sparse reward to ~92\%, and a behaviour with ~0.5\% base probability from 10\% under
sparse reward to ~49\%.
That work constructs its dense signal by hand and says so explicitly. VinePPO~\citep{vineppo}
shows that a learned critic cannot supply such a signal --- near-chance at ranking
five alternative next steps despite ~65\% of its absolute value predictions landing
within 0.05 --- and replaces it with Monte-Carlo branching. The 2025--26 step-credit
literature has since produced many ways to make credit finer, each adding
information and reporting downstream wins.

\textbf{The open question is therefore not whether dense credit helps, but how accurate
it must be.} Methods in this literature do measure estimator accuracy and do
report their overhead --- VinePPO~\citep{vineppo}, RREDCoT~\citep{rredcot} and HCAPO~\citep{hcapo} all do one or both. What none
states is an accuracy \emph{requirement}: how good the credit signal has to be before
using it is better than not using it.

\textbf{Our headline result is a precondition, not a method.} One principle
carries the paper; the remaining results are its mechanism, its diagnostic, its
regime dependence, and its economics.

\begin{quote}
\textbf{The Fidelity--Resolution Principle.} Finer temporal credit is useful only
when value differences can be estimated reliably at that temporal resolution.
Below that regime, localization can be worse than retaining coarse outcome credit.
\emph{Reliably} is not a single number: at one and the same correlation with the
true transition values, the resolution an estimator can support depends on the
\textbf{shape} of its error --- whether that error persists across iterations, and
whether it is shared across states the estimator treats alike.
\end{quote}

In support:

\textbf{(i) A robustly harmful regime, and a comparator-dependent crossover band.}
The robust finding, in the eight controlled worlds of Section~\ref{sec:frontier}, is the harmful end: at $\rho_{\Delta V}=0.05$ localized credit is
significantly worse than critic-free outcome-level training in 8 of 8 worlds, per
training iteration and at a common budget of environment interactions alike.
Against a same-objective coarse comparator that shares the estimator and the
objective it is worse in 6 of 8 per training iteration, but at a common
interaction budget that contrast shrinks to a mean of $-0.04$ (return) or $-0.06$
(success rate) and is significant in only 3 or 6 of 8 respectively; against that comparator the harm at a
common budget is modest at both $\rho_{\Delta V}=0.05$ and $0.2$ (about $-0.04$ to
$-0.09$ AUC). In the second, stochastic family of Section~\ref{sec:horizon} the
ladder stops at $\rho_{\Delta V}=0.2$, where localized credit is still significantly
better than critic-free training in 7 of 12 cells; $\rho_{\Delta V}=0.05$ was not run
there. The benefit does not decay
to zero as values degrade; it changes sign. The \emph{location} of the sign change
is less stable --- approximately $0.2$--$0.4$ depending on the comparator --- and
we report it as a band rather than a threshold. To our knowledge, prior work has
not mapped a continuous transition-value fidelity frontier that exhibits a sign
reversal relative to coarse outcome credit. \citet{vpr} report (in their first version) that sufficiently
unreliable dense supervision can be harmful, which we cite as corroboration rather
than contrast: they vary oracle strength at three levels without a fidelity
metric, where we degrade transition fidelity continuously and locate where the
sign changes.

\textbf{(ii) The admissible resolution is set by the \emph{shape} of the
estimator's error, not by its magnitude.} The band in (i) is measured under error
drawn independently per state and redrawn each iteration. We expect neither
property to hold for a learned critic (an assumption; we do not measure a real
critic's error shape), and both matter. Making the error persist across iterations
--- as a fixed function of state, the form we assume a critic's error takes --- does not
add error: the resampled and frozen decompositions satisfy the law of total
variance at every rung, to within $3\%$ on the standard-deviation scale ($5\%$ on the variance scale). It changes what the error does.
Resampled, it is a variance term that averages away over training; frozen, the
same quantity is, at $\rho_{\Delta V}=0.05$ and at the one policy in two worlds
where we compute exact gradients, an offset of $3.4$--$4.2$ times $\|g^\star\|$
that drops alignment from $\cos>0.97$ to $0.20$--$0.33$ for the frozen error we assume a learned critic
has, and that would accumulate across updates if its direction persists
as the policy changes. The control is that this is specific to the arm the
algebra names: run through the same ladder under both regimes, the coarse arm
$R-\hat V(s_t)$ --- a pure state baseline --- shows no systematic sensitivity to
persistence at any fidelity, while the localized arm loses $0.141$ AUC at
$\rho_{\Delta V}=0.2$. A general sensitivity to frozen noise would have moved
both. Making it \emph{structured}
--- shared across states the estimator treats alike --- costs more still: holding
$\rho_{\Delta V}$ fixed and varying only structure, the structured arm is worse in
\textbf{8 of 8} worlds at \emph{every} fidelity tested, and the crossing against
critic-free training moves from $0.39$ to $0.77$ (interpolated). The mechanism is that structured
error cancels on within-class transitions and concentrates on the class-changing
ones, which are the steps localized credit exists to score. We expect a value
model trained to generalise to sit nearer the unfavourable end, since
generalisation is what makes errors shared across states; that is an argument,
not a measurement (Section~\ref{sec:criticshape}).

\textbf{(iii) Resolution is a continuous dial, and its optimum tracks fidelity,
reaching the coarse endpoint only at low fidelity.} Localized and coarse credit are
not two methods to choose between. At $\gamma=1$ they are generalised advantage
estimation at $\lambda=0$ and $\lambda=1$, which we verify numerically. Sweeping
$\lambda$ across $5$ settings, $6$ fidelities and $8$ environments ($62{,}400$
runs including learning-rate selection, $37{,}440$ of them new) makes the
fidelity--resolution principle a prediction that could fail, and it does not:
$\lambda^{\star}$ moves from $0.25$ to $1$ as $\rho_{\Delta V}$ falls from $0.95$
to $0.05$, with a rank correlation against fidelity negative in $8$ of $8$ worlds.
Down to $\rho_{\Delta V}=0.4$ the optimum is interior: $\lambda=1$ --- refusing the
critic's interior --- loses to the best interior setting by $0.11$--$0.14$ AUC at
every such fidelity, in $8$ of $8$ worlds. Below the crossover band the optimum is
the coarse endpoint, and that is where the dial stops helping: at
$\rho_{\Delta V}=0.2$ coarse credit is indistinguishable from using no critic at
all ($-0.011$ AUC, $[-0.054,+0.031]$), and at $\rho_{\Delta V}=0.05$ it still
scores $-0.476$, so no setting of the dial repairs a critic that poor. The
prescription therefore has two regimes: while fidelity is high, shorten the
horizon over which the critic's interior is trusted; below the band, use coarse
credit or no critic --- the regime in which the point estimate of the learned
critic we measure sits.

\textbf{(iv) The benefit is regime-dependent.} Under constructed and measured credit
ambiguity --- where successful trajectories contain bad actions 99--100\% of the time
and failed trajectories contain good ones 86--100\% of the time --- the gain from
exact localized credit, averaged over densities, grows monotonically with horizon, 5.2$\times$ from H=8 to H=64
(a ratio of point estimates, without an interval).

\textbf{(v) Accuracy has a price that can exceed its value.} Charging every branch
rollout as an environment interaction, broad Monte-Carlo estimation needs
3.2--29.7$\times$ more total interactions than critic-free GRPO~\citep{grpo} to reach the same target (averaged over cells at each horizon; 2.3--54.2$\times$ per cell),
with no break-even K in 12/12 cells.

We also replicate, with a disjoint-reference protocol, VinePPO's finding that a
critic can be skilled on $V(s)$ and useless on $\Delta V$: the one critic we measured (fit on 254 problems for 2 epochs) reaches
$\rho(V) = +0.519$ (pooled across problems) and $\rho_{\Delta V} = 0.106\,[-0.004,+0.213]$. Its point estimate lies below every crossover estimate of (i), all measured in the tabular worlds, though the interval
reaches the band's lower edge, the $0.20$ crossing against the same-objective coarse
comparator (it stays below the $0.30$ crossing against critic-free training). We do \emph{not} place it on the
shape axis of (ii): Section~\ref{sec:criticshape} reports two candidate
statistics and shows both are confounded, one by grain and one by the sparsity of
the target, so the shape coordinate of a real critic remains unmeasured. We
report that at length because it is the measurement (ii) asks the field to make.

\textbf{Scope, stated up front rather than deferred to limitations.} Results (i)-(v)
are established in controlled finite MDPs ((i)--(iii) with exact on-policy values;
(iv) and (v) in separate stochastic worlds). The LLM
measurements supply estimator \emph{operating points} on that axis; they do not
independently establish the frontier at LLM scale, and we do not claim they do.
What the combination supports is a conditional (and Section~\ref{sec:horizon} finds that the threshold does not carry over unchanged even to a second family of tabular worlds): \emph{if} the threshold transfers, then
a critic measuring $\rho_{\Delta V} = 0.106$ is, at its point estimate, on the wrong side of it. Testing that
antecedent requires a long-horizon LLM training comparison we have not run.

Result (v) is also the least novel of the five. That broad Monte-Carlo
estimation is expensive is already assumed in practice, and VinePPO reports MC
branching repaying its cost against a critic baseline on wall-clock. We present
(v) as quantification on a common budget axis, with its scope stated, rather
than as a discovery.

%% file: tab_graddiag.tex
\begin{table}[t]\centering\small
\caption{Exact-gradient diagnostic in \textbf{two} of the eight MDPs, at one fixed policy: 3{,}000 batches for the i.i.d.\ and broadcast rows, 20 draws of $1{,}500$ batches for the frozen rows. $\widehat{\|b\|^2}$ is a split-sample estimate of squared bias relative to $\|g^\star\|^2$: random halves $A,B$ give $\langle\bar g_A-g^\star,\ \bar g_B-g^\star\rangle$, unbiased and \emph{may be negative when the true bias is zero}. For every i.i.d.\ row, localized and coarse, the 95\% interval (batch bootstrap of the all-pairs estimate, excluding pairs formed from the same batch; Appendix~\ref{app:methods}) contains zero; the widest are $[-0.018,+0.029]$ and $[-0.015,+0.013]$ at $\rho_{\Delta V}=0.05$. \textbf{The two localized blocks differ only in whether the value error persists across iterations.} Under i.i.d.\ error, redrawn every batch, the bias term of Proposition~\ref{prop:1} is zero in expectation by construction, since $\varepsilon$ is zero-mean and independent of the policy; the null in that block is therefore an identity, not a measurement, and the informative column is the dispersion. The two localized blocks are \textbf{not independent error budgets}: they satisfy $\mathrm{sd}_{\mathrm{iid}}^2 = \mathrm{sd}_{\mathrm{frozen}}^2 + \widehat{\|b\|^2}_{\mathrm{frozen}}$ at every rung in both worlds to within $3\%$ on the standard-deviation scale ($5\%$ on the variance scale), so the error per update is the \emph{same size} either way and persistence decides only whether it averages out across updates or accumulates as a fixed offset. The broadcast row's large $\widehat{\|b\|^2}$ is in turn almost all scalar shrinkage: solving for $\mathbb{E}[\hat g]$ from the bias and the cosine jointly gives $0.069\,g^\star$ and $0.073\,g^\star$, with orthogonal components of $0.0069$ and $0.0095$ of $\|g^\star\|$, which a per-arm learning-rate sweep absorbs. Frozen rows are the mean over 20 draws; each draw is one critic realisation. Coarse rows are given at three fidelities because its dispersion also grows with noise, though from a higher floor and more slowly than the localized arm. The coarse arm is run frozen as a control: $R-\hat V(s_t)$ is a pure state-dependent baseline, so it stays unbiased however $\varepsilon$ behaves, which locates the bias in the localized $\delta_t$'s dependence on $\varepsilon(s_{t+1})$ and hence on the action.}\label{tab:graddiag}
\begin{tabular}{lrrr rrr}\toprule
& \multicolumn{3}{c}{\texttt{depot\_base}} & \multicolumn{3}{c}{\texttt{depot\_tight}} \\
\cmidrule(lr){2-4}\cmidrule(lr){5-7}
estimator & $\widehat{\|b\|^2}$ & $\cos$ & $\mathrm{sd}/\|g^\star\|$ & $\widehat{\|b\|^2}$ & $\cos$ & $\mathrm{sd}/\|g^\star\|$ \\\midrule
\multicolumn{7}{l}{\emph{localized, i.i.d.\ $\varepsilon$ (redrawn each iteration)}} \\
\quad exact $V$ & +0.0000 & 0.9999 & 0.67 & -0.0000 & 1.0000 & 0.42 \\
\quad $\rho_{\Delta V}=0.8$ & +0.0000 & 0.9999 & 0.85 & -0.0000 & 1.0000 & 0.54 \\
\quad $\rho_{\Delta V}=0.6$ & +0.0000 & 0.9998 & 1.14 & -0.0000 & 0.9999 & 0.74 \\
\quad $\rho_{\Delta V}=0.4$ & +0.0001 & 0.9995 & 1.73 & -0.0001 & 0.9998 & 1.13 \\
\quad $\rho_{\Delta V}=0.3$ & +0.0001 & 0.9991 & 2.31 & -0.0001 & 0.9997 & 1.52 \\
\quad $\rho_{\Delta V}=0.2$ & +0.0003 & 0.9980 & 3.47 & -0.0003 & 0.9992 & 2.29 \\
\quad $\rho_{\Delta V}=0.1$ & +0.0010 & 0.9922 & 6.95 & -0.0009 & 0.9969 & 4.60 \\
\quad $\rho_{\Delta V}=0.05$ & +0.0027 & 0.9708 & 13.89 & -0.0031 & 0.9876 & 9.20 \\
\midrule
\multicolumn{7}{l}{\emph{localized, frozen $\varepsilon$ (one draw per run)}} \\
\quad $\rho_{\Delta V}=0.8$ & +0.0304 & 0.99\,\tiny$\pm$0.01 & 0.84 & +0.0228 & 0.99\,\tiny$\pm$0.01 & 0.53 \\
\quad $\rho_{\Delta V}=0.6$ & +0.0932 & 0.96\,\tiny$\pm$0.02 & 1.10 & +0.0526 & 0.98\,\tiny$\pm$0.02 & 0.70 \\
\quad $\rho_{\Delta V}=0.4$ & +0.2404 & 0.90\,\tiny$\pm$0.05 & 1.65 & +0.1144 & 0.95\,\tiny$\pm$0.03 & 1.06 \\
\quad $\rho_{\Delta V}=0.3$ & +0.4716 & 0.83\,\tiny$\pm$0.08 & 2.18 & +0.2483 & 0.91\,\tiny$\pm$0.04 & 1.40 \\
\quad $\rho_{\Delta V}=0.2$ & +1.3917 & 0.68\,\tiny$\pm$0.14 & 3.30 & +0.7648 & 0.75\,\tiny$\pm$0.12 & 2.13 \\
\quad $\rho_{\Delta V}=0.1$ & +4.5200 & 0.42\,\tiny$\pm$0.19 & 6.65 & +3.7842 & 0.46\,\tiny$\pm$0.21 & 4.16 \\
\quad $\rho_{\Delta V}=0.05$ & +17.8 & 0.20\,\tiny$\pm$0.24 & 13.21 & +11.3 & 0.33\,\tiny$\pm$0.20 & 8.43 \\
\midrule
\multicolumn{7}{l}{\emph{coarse $R-\hat V(s_t)$, a pure state baseline: unbiased under \textbf{both} regimes}} \\
\quad exact $V$ & -0.0004 & 0.9990 & 2.62 & -0.0001 & 0.9996 & 1.64 \\
\quad $\rho_{\Delta V}=0.4$, i.i.d. & -0.0003 & 0.9988 & 2.83 & -0.0001 & 0.9995 & 1.78 \\
\quad $\rho_{\Delta V}=0.4$, frozen & -0.0007 & 1.00\,\tiny$\pm$0.00 & 2.83 & -0.0002 & 1.00\,\tiny$\pm$0.00 & 1.79 \\
\quad $\rho_{\Delta V}=0.05$, i.i.d. & +0.0026 & 0.9835 & 9.77 & -0.0013 & 0.9941 & 6.27 \\
\quad $\rho_{\Delta V}=0.05$, frozen & +0.0037 & 0.97\,\tiny$\pm$0.00 & 9.67 & +0.0020 & 0.99\,\tiny$\pm$0.00 & 6.25 \\
\midrule
total-matched broadcast, exact $V$ & +0.8670 & 0.9950 & 0.16 & +0.8594 & 0.9917 & 0.10 \\
\bottomrule\end{tabular}\end{table}

%% file: sec3_frontier.tex
\textbf{Setup.} Finite MDPs with exact on-policy $V^\pi$ by backward induction over the
truncated horizon. Two arms share an identical signed per-episode total: a
\emph{total-matched broadcast} arm spreading $(R - V(s_0))/T_i$ over steps, and a \emph{localized} arm
using $\delta_t$. Only placement differs. We additionally compare against \emph{critic-free}
GRPO~\citep{grpo}, which uses no value function at all and is the practical alternative a
practitioner keeps if they decline to estimate values.

Value quality is controlled directly: $\hat V = V + \varepsilon$ with $\varepsilon$ fixed per state and
calibrated analytically so that $\mathrm{corr}(\hat\delta, \delta)$ hits a target $\rho_{\Delta V}$. Calibration is
on $\Delta$, not on V; these are materially different scales --- at one noise level we
measure $\rho(V) = 0.909$ while $\rho_{\Delta V} = 0.581$.

\textbf{Result.} Across 8 worlds $\times$ 12 fidelity levels, 100 paired seeds per cell on the
noisy injected-noise rungs (60 on the exact-$V$ and Monte-Carlo rungs, which were not extended), with
the learning rate selected per arm from a 20-seed sweep. The twelve levels are
eight injected-noise rungs --- exact $V$, then $\rho_{\Delta V} \in \{0.95, 0.9, 0.8,
0.6, 0.4, 0.2, 0.05\}$ --- and four Monte-Carlo rungs at $K \in \{2, 4, 8, 16\}$
branch rollouts per state, whose fidelity is a consequence of $K$ rather than a
target. Results:

\begin{itemize}
\item localized credit significantly beats critic-free outcome-level training down to $\rho_{\Delta V}\approx0.4$;
\item the advantage vanishes within a \textbf{comparator-dependent crossover band}:
median $\rho_{\Delta V}=0.30$ against critic-free outcome-level training (four
worlds cross at $0.4$, three at $0.2$, one only at $0.05$), $0.20$ against the
same-objective coarse arm (five at $0.2$, three at $0.4$) and $0.40$ against the
total-matched broadcast control;
\item \textbf{below the band it inverts}: at $\rho_{\Delta V}=0.05$ localized credit
is significantly worse than critic-free training in \textbf{8 of 8} worlds, and
worse than the same-objective coarse comparator in \textbf{6 of 8} (negative in
all 8) per training iteration; at a common interaction budget the coarse contrast
is small, about $-0.04$ to $-0.09$ AUC at both $0.05$ and $0.2$, and significant
in only 3--6 of 8 worlds (Appendix~\ref{app:setup}).
\end{itemize}

The benefit does not fade to zero as values degrade; it changes sign. To our
knowledge, prior work has not mapped a continuous transition-value fidelity
frontier demonstrating a sign reversal relative to critic-free training that also
appears against same-objective coarse credit.

\textbf{Limits.} At high fidelity the localized arm reaches AUC 0.940--0.959 against a
maximum of 1.0 and saturates by iteration 10, so effects there are \textbf{lower
bounds}. Learning rate was swept per arm rather than matching gradient mass: the
absolute advantage mass differs by 2.46$\times$, and rescaling would have measured
learning rate instead of placement.

\begin{figure}[t]\centering
\includegraphics[width=0.72\textwidth]{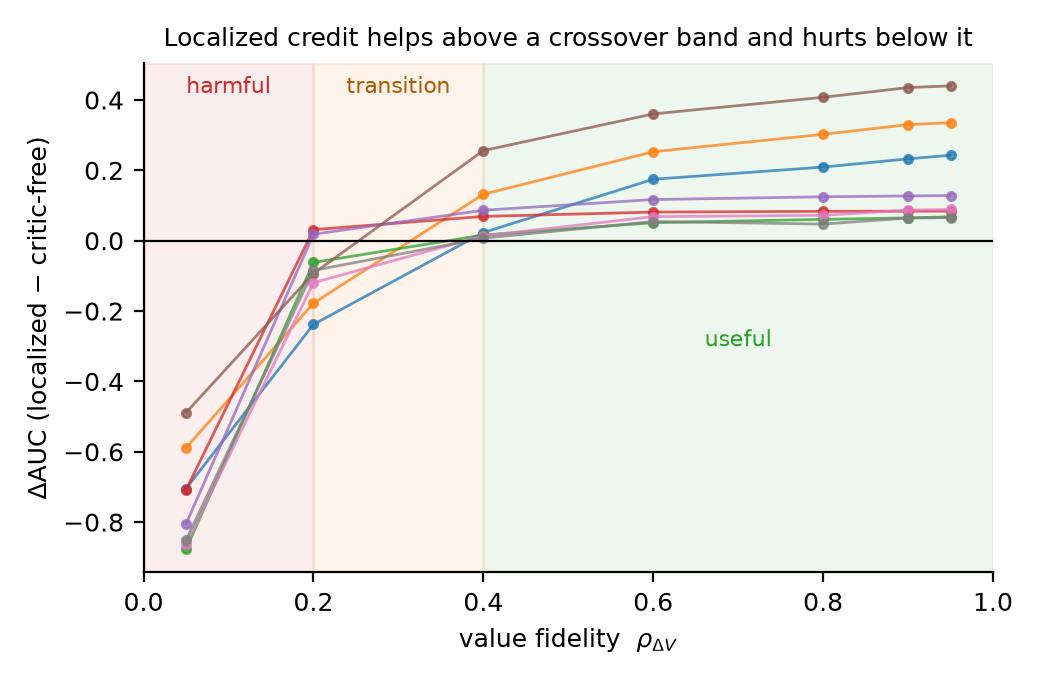}
\caption{$\Delta$AUC of localized credit relative to critic-free GRPO as a
function of transition-value fidelity, one line per environment, \textbf{under
value error redrawn each iteration}; Figure~\ref{fig:persistence} gives the same
frontier under persistent error, where the harmful regime is wider. The advantage
vanishes within a comparator-dependent band ($0.30$ against critic-free training, $0.40$ against the total-matched broadcast control) and inverts below it; at $\rho_{\Delta V}=0.05$ localized credit is significantly worse in 6/8 against the coarse arm, 8/8 against critic-free training (counts from 100 paired seeds, the i.i.d.\ arm of the persistence experiment; the plotted lines are its first 60 seeds).
Effects at the high-fidelity end are lower bounds: the localized arm saturates
there.}\label{fig:frontier}
\end{figure}

\begin{figure}[t]\centering
\includegraphics[width=0.62\textwidth]{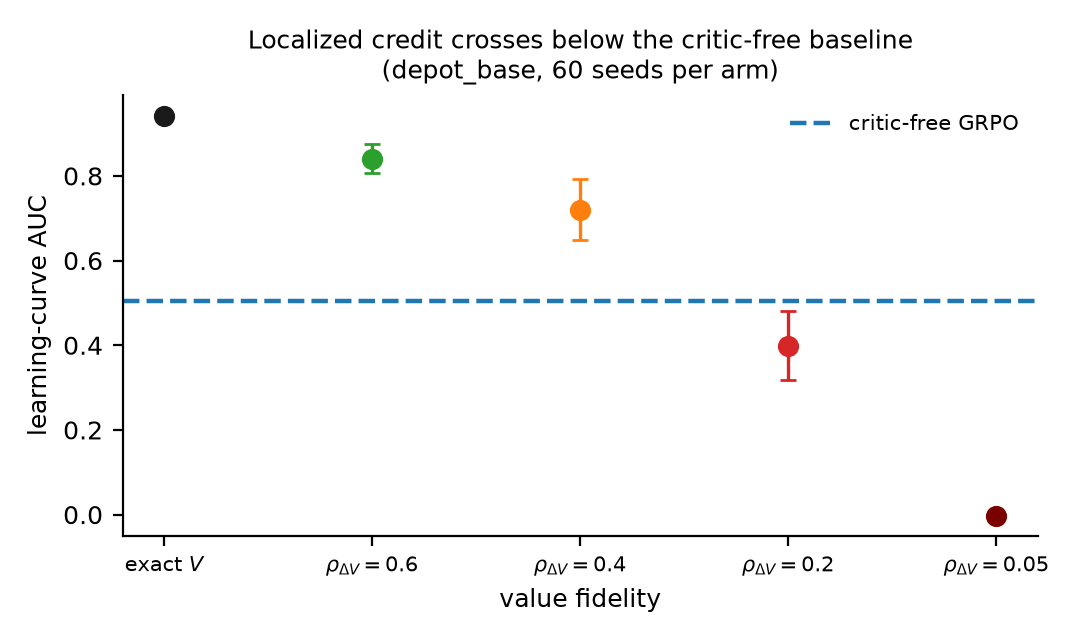}
\caption{Learning-curve area against value fidelity for one world, with the
critic-free baseline marked. Localized credit crosses below the baseline between
$\rho_{\Delta V}=0.4$ and $0.2$; error bars are 95\% CIs of the localized
arm's mean AUC over 60 seeds (per arm, not paired differences).}\label{fig:curves}
\end{figure}

\paragraph{The comparators do not give the same crossing} Against critic-free
outcome-level training the median crossing is $\rho_{\Delta V}=0.30$;
against the total-matched broadcast arm it is $0.40$, and against the coarse arm
$0.20$. We report all three rather than
choosing. Part of the gap is a property of the grid convention rather than of
the comparator: that convention reads off the first rung at which the advantage
stops being \emph{significant}, so it also reflects each comparison's power, and
under the interpolated convention below the crossings against critic-free
training, the broadcast arm and the coarse arm are nearly identical
($0.337$, $0.315$ and $0.304$ under i.i.d.\ error). The primary claim of this paper does not rest on the exact crossing ---
it rests on the existence of a regime, well below either value, in which
localization is \emph{worse} than not localizing. At $\rho_{\Delta V}=0.05$ the
point estimate is negative in \textbf{8 of 8} worlds against the same-objective
coarse comparator and significant in \textbf{6 of 8}; against critic-free
outcome-level training it is significant in 8 of 8. Against critic-free training
the effect is robust to how learning is budgeted; against the coarse comparator its
extent at $\rho_{\Delta V}=0.05$ depends on it (below).

\paragraph{Is the harm caused by localization, or by our normalisation?} The
total-matched broadcast control equalises signed episode totals by dividing by
$T_i$, which reweights episodes by inverse length and, as
Table~\ref{tab:graddiag} shows, shrinks its gradient by more than an order of
magnitude ($\mathbb{E}[\hat g] \approx 0.07\,g^\star$, with under $1\%$ of
$\|g^\star\|$ orthogonal to it). A per-arm learning-rate sweep absorbs a scalar,
so this is a caveat about the objective it optimises rather than about the
direction it points. To separate
temporal placement from that normalisation we add a \emph{same-objective coarse}
arm, $A_t = R - \hat V(s_t)$: it credits the whole episode return at every step,
uses the same estimator, optimizer, learning-rate grid, seeds and rollout budget,
and does \emph{not} divide by trajectory length. Because a state-dependent baseline
leaves the expected policy gradient unchanged for any $\hat V$, this arm is
unbiased at every fidelity (Table~\ref{tab:graddiag}), so a difference between it
and localized credit is attributable to placement. Its unbiasedness does not
depend on how the value error behaves over time: $R-\hat V(s_t)$ does not involve
$s_{t+1}$, so it survives the frozen-$\varepsilon$ regime that biases localized
credit heavily ($\widehat{\|b\|^2}\le0.0037$ and $\cos\ge0.97$ at
$\rho_{\Delta V}=0.05$, against $17.8$ and $0.20$ for the localized arm). The
comparator is therefore clean in both regimes, and the contrast isolates the
localized $\delta_t$'s dependence on the \emph{successor} state.

Table~\ref{tab:comparators} gives the result, and it qualifies the headline.
Against this clean comparator the harmful regime persists --- localized credit is
significantly worse in \textbf{6 of 8} worlds at $\rho_{\Delta V}=0.05$ (negative
in all 8), by up to $0.48$ AUC --- but it is \textbf{not universal}, where against critic-free
outcome-level training and against the total-matched broadcast control it
reaches 8 of 8.
This is a per-iteration result. At a common budget of environment interactions,
where a collapsed localized policy that rarely terminates early spends its budget
in a third to a half as many iterations, the coarse contrast at $\rho_{\Delta V}=0.05$
shrinks to a mean of $-0.04$ on return and $-0.06$ on success rate, significant
in $3$ and $6$ of $8$ worlds respectively, with $2$ significantly in the other
direction on return (up to $3$ across the budgets of Appendix~\ref{app:setup}); at $\rho_{\Delta V}=0.2$ it is about $-0.09$ and significant in $5$ of $8$
($4$--$7$ across budgets), while the harm against critic-free training at $0.05$
stays at $8$ of $8$ (Appendix~\ref{app:setup}). Against the clean comparator,
then, the harm at a common budget is modest and no longer concentrated at the
floor of the ladder.
We report all three. The harmful regime is therefore a robust phenomenon that is
nonetheless comparator-dependent in its extent, which is consistent with this
paper's broader claim that admissible credit resolution is a property of the
estimator \emph{and} the comparison in use.

\input{tab_comparators}

\paragraph{The frontier under persistent value error.} The ladder above redraws
$\varepsilon$ each iteration, which makes the error average out over a run. We
re-ran the whole frontier under both regimes at matched marginal noise, with the
same protocol --- learning rate chosen per (world, rung, arm, regime) on a
20-seed selection block, evaluated on a disjoint 100-seed block, seeds paired ---
so the two differ only in persistence. Under the crossing convention used
throughout this paper --- the first rung at which the advantage stops being
significantly positive, median over worlds --- the i.i.d.\ arm gives $0.30$
against critic-free training and $0.40$ against the broadcast control. That arm
is not an independent replication of the frontier: it \emph{is} the frontier of
Table~\ref{tab:comparators} at $100$ seeds, and every i.i.d.\ count in this
paper is taken from it. Its first $60$ seeds, which Figures~\ref{fig:frontier}
and~\ref{fig:curves} plot, give the same picture with four counts on the other
side of the significance boundary: at $\rho_{\Delta V}=0.2$, harm against
critic-free training ($5$ rather than $6$ of $8$, \texttt{depot\_base}) and against
the coarse arm ($4$ rather than $6$); at $\rho_{\Delta V}=0.4$, a significant benefit
over the coarse arm ($3$ rather than $5$) and over the broadcast ($2$ rather than $3$),
which puts the coarse-arm crossing at $0.40$ rather than $0.20$.

The headline is unchanged: localized credit is significantly worse in
\textbf{8 of 8} worlds at $\rho_{\Delta V}=0.05$ under \emph{both} regimes,
against both comparators. What changes is the extent of the harmful regime, and
it changes in one direction --- harm arrives at \emph{higher} fidelity when the
error persists. At $\rho_{\Delta V}=0.2$, significant harm against critic-free
training goes from 6 of 8 worlds to \textbf{7 of 8} and the mean $\Delta$AUC from
$-0.091$ to $-0.232$; against the broadcast control, from 5 of 8 to 6 of 8 and
$-0.066$ to $-0.178$. At $\rho_{\Delta V}=0.4$, where the i.i.d.\ ladder shows
harm in no world against either comparator, the frozen ladder shows it in one,
and the mean contrast against the broadcast control turns negative
($+0.052 \to -0.011$). The crossing moves too, but by less than the rung grid
suggests. Under this paper's convention --- the first rung at which the advantage
stops being significantly positive, median over worlds --- it goes from $0.30$ to
$0.40$ against critic-free training. That step is a median landing on either side
of a grid node: two of eight worlds move up (one from $0.2$, one from $0.05$) and
the median follows them across. Locating each world's
crossing instead by linear interpolation of its $\Delta$AUC$(\rho_{\Delta V})$
curve through zero, and bootstrapping over worlds, the shift is
$\mathbf{+0.068}$ $[+0.025,+0.123]$ in $8$ of $8$ worlds --- from $0.337$
$[0.197,0.382]$ to $0.387$ $[0.320,0.407]$. Real, and small.

The same grid conceals the opposite error on the other contrast. Against the
broadcast control the convention reports no movement at all --- $0.40$ in both
regimes, though in \emph{every} world under persistence rather than five of eight
--- while interpolation shows this is the contrast that moves \emph{most}:
$+0.121$ $[+0.061,+0.222]$, $8$ of $8$ worlds, from $0.315$ to $0.421$. A crossing
reported as a grid node can overstate a shift on one comparator and hide it on
another in the same experiment, which is why we give both conventions throughout
and treat the interpolated figure as the estimate.

\paragraph{The coarse arm is the control, and it behaves as the algebra says.}
Proposition~\ref{prop:1} locates the persistence bias in the localized
$\delta_t$'s dependence on $\varepsilon(s_{t+1})$; the coarse arm
$R - \hat V(s_t)$ uses $\hat V$ only as a state baseline, which cannot bias the
gradient however the error is drawn. The gradient diagnostic confirms that
($\|b\|^2 \le 0.0037$, $\cos \ge 0.97$ under frozen error), but that is a
statement about gradients, and the claim this section makes is about learning. We
therefore ran the coarse arm through the same ladder under both regimes --- $8$
worlds $\times$ $7$ rungs $\times$ $2$ regimes, learning rate selected per cell,
$100$ paired evaluation seeds, $29{,}120$ runs --- and it is insensitive to
persistence. Six of seven rungs have intervals containing zero, the signs
alternate, and no effect exceeds $0.026$ AUC; the one rung that excludes zero
($\rho_{\Delta V}=0.05$, $+0.019$) favours the \emph{frozen} regime, which is not
a harm. The localized arm on the same seeds loses $-0.141$ $[-0.173,-0.106]$ at
$\rho_{\Delta V}=0.2$ and is significantly worse under persistence at four
consecutive rungs. One arm feels persistence and the other does not, which is
what the decomposition predicts and is the strongest evidence we have that the
effect is the one named rather than a general sensitivity to noise that happens
to be frozen.

This also lets the same-objective comparison of
Section~\ref{sec:frontier} be reported under persistence rather than only under
i.i.d.\ error. Localized credit beats the coarse arm down to
$\rho_{\Delta V}=0.6$ in $8$ of $8$ worlds under both regimes. Below that
persistence bites: at $\rho_{\Delta V}=0.2$ the contrast deepens from $-0.054$
$[-0.093,-0.022]$ to $-0.221$ $[-0.285,-0.158]$, and is significant in $6$ of
$8$ worlds (negative in $7$) under i.i.d.\ error and in $8$ of $8$ under
persistence. The interpolated crossing moves $0.304$ $[0.269,0.382]$ to $0.375$
$[0.355,0.500]$, a paired shift of $+0.098$ $[+0.021,+0.197]$ in $7$ of $8$
worlds --- the same direction as the critic-free contrast, and like it resolved
at $95\%$. Fourteen of $112$ cells chose a grid-edge learning
rate, all at $\rho_{\Delta V}=0.05$.

The i.i.d.\ crossing estimates are therefore \textbf{optimistic} for any critic
whose error persists: they are measured under an error model that cannot bias the
gradient, and a persistent error --- as we assume, without measuring it, a learned
critic's largely is --- makes fine-grained credit harmful at fidelities where the
i.i.d.\ ladder still shows it helping.

\subsection{Error shape at matched fidelity}\label{sec:structure}

Persistence moved the crossing once. The question this section answers is whether
$\rho_{\Delta V}$ is the right summary of a value estimate at all --- whether two
critics with the \emph{same} measured fidelity but differently shaped error are
interchangeable. They are not, and the gap is larger than the gap persistence
opened.

We vary $\kappa$, the class-structured fraction of the error defined in
Section~\ref{sec:theory}, over $\{0,\,0.5,\,0.9\}$ at each of six rungs from
$\rho_{\Delta V}=0.95$ down to $0.2$, holding $\rho_{\Delta V}$ fixed by
per-iteration calibration --- solved exactly on the realised batch for $\kappa>0$,
by the variance formula for $\kappa=0$, so the calibration procedure also differs
between arms (Section~\ref{sec:theory}). All other things are
equal by construction: the same worlds, the same learning-rate protocol
(20-seed selection block, disjoint 100-seed evaluation block, seeds paired), the
same 100 iterations, the same critic-free comparator. $\kappa=0$ runs the same
code path, seeds and error draws as the frozen arm of the previous section and
reproduces its per-seed results exactly (median crossing $0.40$); this is a
determinism check, not an independent replication.

\begin{figure}[t]\centering
\includegraphics[width=0.78\textwidth]{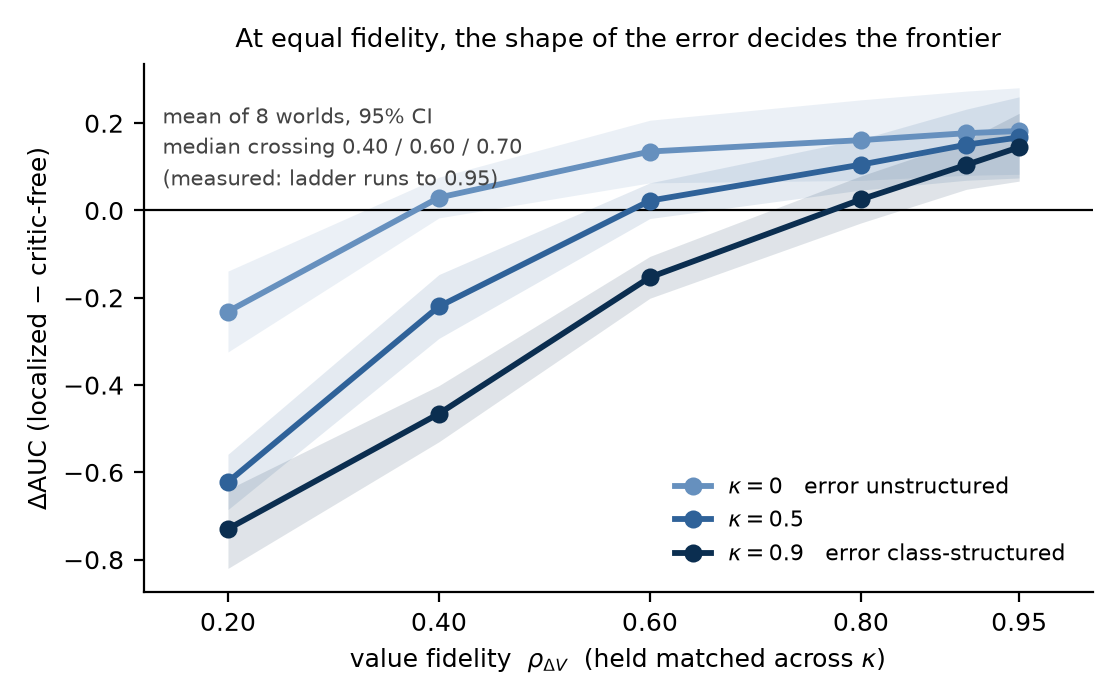}
\caption{$\Delta$AUC against critic-free training as a function of fidelity, for
three error shapes at \emph{matched} $\rho_{\Delta V}$. $\kappa$ is the fraction
of the value error shared across a bisimulation class rather than drawn per state.
Structure alone --- no change in how accurate the critic is by the standard
measure --- moves the interpolated crossing from $0.39$ to $0.77$ ($0.40$ to
$0.70$ on the rung grid).}\label{fig:structure}
\end{figure}

Table~\ref{tab:structure} and Figure~\ref{fig:structure} give the result.
\textbf{At every rung, structured error is significantly worse than unstructured
error of the same fidelity in 8 of 8 worlds}, by $0.136$, $0.288$, $0.495$ and
$0.498$ AUC as $\rho_{\Delta V}$ falls from $0.8$ to $0.2$ (paired, same seeds).
The median crossing moves monotonically, $0.40 \to 0.60 \to 0.70$, and never
decreases with $\kappa$ in any individual world. The interpolated crossings are
$0.387$ $[0.320,0.407]$, $0.593$ $[0.518,0.668]$ and $0.772$ $[0.673,0.830]$, with
non-overlapping intervals, and the paired per-world shifts against $\kappa=0$ are
$+0.210$ $[+0.191,+0.249]$ and $+0.375$ $[+0.343,+0.444]$, both in $8$ of $8$
worlds. On the interpolated estimate the doubling is a doubling; the rung grid,
which places four worlds at $0.6$ and four at $0.8$, understates it. \textbf{These
crossings are located, not censored.} A crossing reported at the top rung of a
grid asserts something the grid cannot show, and $\rho_{\Delta V}=0.8$ --- where
half of the $\kappa=0.9$ worlds cross --- is the top rung this comparison would
otherwise have needed. The ladder therefore runs on to $0.9$ and $0.95$, where the
$\kappa=0.9$ arm is significantly positive in $8$ of $8$ worlds
($+0.105$ and $+0.145$ mean $\Delta$AUC), so every $\kappa=0.9$ crossing lies
inside the measured range rather than at its edge. At $\rho_{\Delta V}=0.6$ --- a
fidelity the unstructured ladder places comfortably inside the useful band, with a
mean gain of $+0.135$ and harm in no world --- structured error of identical
fidelity is significantly harmful in \textbf{seven of eight}.

The residual calibration error is small but mostly runs one way. At the lowest
rung the $\kappa=0.9$ arm realises slightly \emph{higher} fidelity than $\kappa=0$
($0.25$ against $0.24$) and is nonetheless much worse, so there the mismatch
understates the effect. From $0.95$ to $0.4$ it runs the other way:
$\kappa=0$ realises $0.96$, $0.93$, $0.85$, $0.65$ and $0.48$ against $0.95$,
$0.90$, $0.81$, $0.64$ and $0.45$ for $\kappa=0.9$, which flatters the structure
gap at those rungs by an amount small relative to it but not zero.

\input{tab_structure}

\paragraph{Is it the structure, or its alignment with the policy?} The classes
the error is shared over are also what the policy shares parameters over, so the
two are confounded by construction. The clean separation is unavailable here ---
a per-state policy cannot solve these worlds at all --- and
Section~\ref{sec:limits} reports that in full. The partial test, shuffling
the partition the error is shared over while leaving the policy's alone, recovers
at most $28\%$, $15\%$, $4\%$ and $2\%$ of the effect at
$\rho_{\Delta V}=0.8, 0.6, 0.4, 0.2$: between $72$ and $98\%$ of the harm
survives de-alignment, and the surviving share \emph{rises} as fidelity falls.
Those percentages are an upper bound, since shuffling also nearly doubles the
rate at which transitions cross a group boundary, which independently predicts
less harm. Alignment therefore accounts for a minority of the effect in these
worlds, and we do not claim it accounts for none.

\paragraph{What this implies for reporting a critic.} A single correlation between
estimated and true transition values is not a sufficient description of a value
estimate for deciding credit resolution. Two critics reported at
$\rho_{\Delta V}=0.6$ can differ by $0.29$ AUC and by whether they help at all,
according to a property nobody currently reports. The measurements in
Section~\ref{sec:deltav} give an operating point on the fidelity axis only; on the
shape axis, we expect a value model trained to generalise across states to sit
near the unfavourable end, because generalisation is what makes errors shared
across states --- an argument that Section~\ref{sec:criticshape} could not turn
into a measurement.

\begin{figure}[t]\centering
\includegraphics[width=0.92\textwidth]{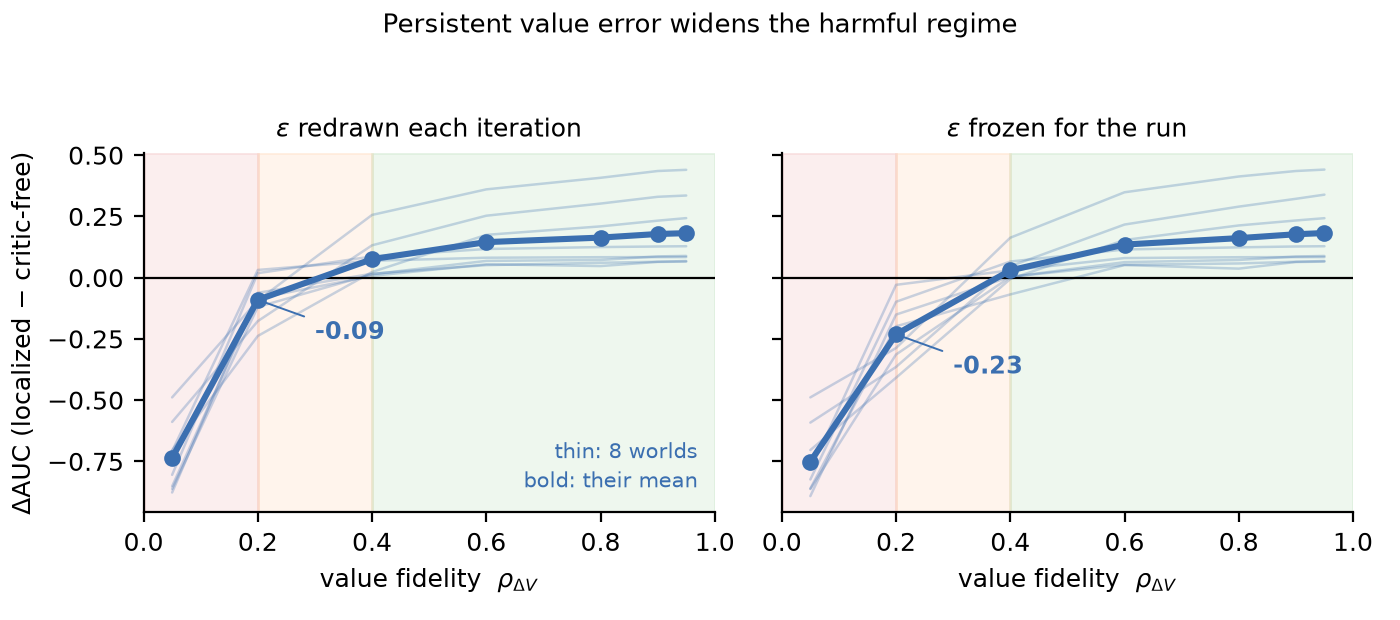}
\caption{The frontier under the two error regimes, at matched marginal noise and
identical protocol, so the panels differ only in whether the value error persists
across iterations. Thin lines are the eight environments, bold is their mean.
Persistence leaves the high-fidelity end and the $\rho_{\Delta V}=0.05$ collapse
alone --- localized credit is significantly worse in 8 of 8 worlds there under
both regimes --- and acts in the middle of the range, where the mean contrast at
$\rho_{\Delta V}=0.2$ moves from $-0.09$ to $-0.23$, significant harm goes from 6
of 8 worlds to 7 of 8, and the interpolated crossing against critic-free
training moves by $+0.068$ $[+0.025,+0.123]$ in 8 of 8 worlds. To the extent a learned critic's error persists (assumed, not measured), the right panel
is the one that speaks to practice.}\label{fig:persistence}
\end{figure}

\subsection{Resolution is a dial, and its optimum moves with fidelity}\label{sec:resolution}

Everything so far compares two placements. They are not two methods. With
$\gamma=1$, generalised advantage estimation at $\lambda=0$ is exactly the
localized arm and at $\lambda=1$ exactly the coarse arm --- verified numerically
here, to machine precision at $\lambda=0$ and to $3\times10^{-16}$ at
$\lambda=1$ with exact values, and to $2\times10^{-15}$ under the injected error
of this sweep. The $\lambda=1$ identity needs two things: that $\hat V$ is zero
on terminal and truncation cells, which a critic knows by construction and our
error model respects (Appendix~\ref{app:setup}), and that the only reward is
terminal, so that reward-to-go equals the episode return.
The two arms compared so far are therefore the endpoints of one dial rather
than alternative methods. Comparing only the endpoints leaves the obvious deflationary reading --- ``noisy
TD(0) loses to Monte-Carlo returns, as it always has'' --- unaddressed, and
leaves the fidelity--resolution principle as a slogan rather than a prediction.

\begin{figure}[t]\centering
\includegraphics[width=\textwidth]{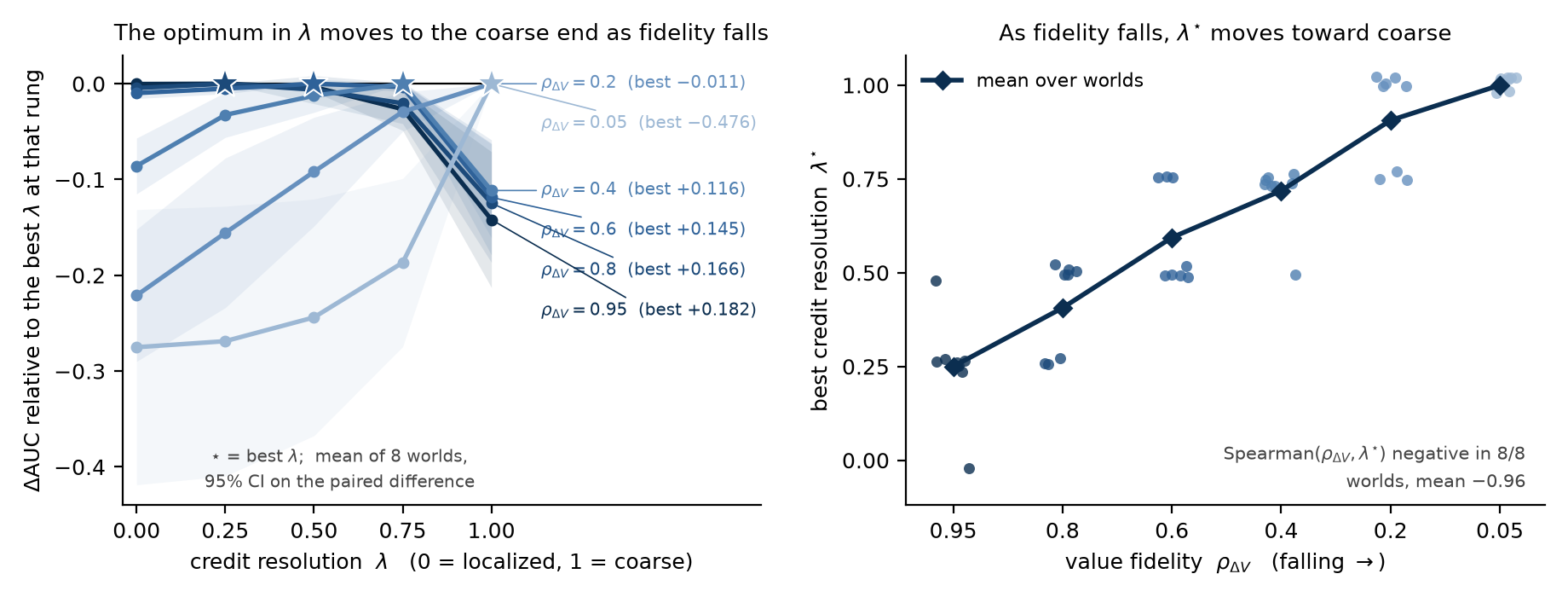}
\caption{Credit resolution swept as a continuous dial, at frozen unstructured
error. \textbf{Left:} the curve in $\lambda$ at each fidelity, plotted as
$\Delta$AUC relative to that rung's own best $\lambda$ so the location of the
optimum is visible --- the absolute levels span $+0.18$ to $-0.75$ and would
hide it. Each curve carries its absolute best in the label. The peak is
interior at $\rho_{\Delta V}\ge0.4$ and at the coarse endpoint $\lambda=1$ at
$\rho_{\Delta V}\le0.2$. \textbf{Right:} the best $\lambda$ per
environment against fidelity, jittered so ties at a grid node stay countable.
The dial moves toward coarse credit as the critic degrades, in every
environment.}\label{fig:resolution}
\end{figure}

Sweeping $\lambda$ makes it a prediction that can fail. If admissible resolution
is set by fidelity, the $\lambda$ that maximises learning must move toward $1$
as $\rho_{\Delta V}$ falls --- the direction the bias--variance bounds of
\citet{kearns2000bias} give for TD($\lambda$) value estimation, here tested for policy
learning against a measured fidelity. If the best $\lambda$ is flat in fidelity, the
principle is wrong as stated. We ran the full grid: $5$ values of $\lambda$ by
$6$ fidelity rungs by $8$ environments, with the per-cell learning rate selected
on $20$ seeds and the result measured on $100$ disjoint seeds --- $62{,}400$
runs including learning-rate selection, of which $37{,}440$ are new: the
$\lambda=0$ and $\lambda=1$ columns reuse runs of the persistence experiment
(Controls, below). Error is frozen and unstructured ($\kappa=0$) throughout, so resolution is
the only thing that varies. Table~\ref{tab:resolution} and
Figure~\ref{fig:resolution} give the result.

\paragraph{The prediction holds.} $\lambda^{\star}$ moves $0.25 \to 0.25 \to 0.5
\to 0.75 \to 1 \to 1$ as $\rho_{\Delta V}$ falls from $0.95$ to $0.05$.
Measured per environment rather than on the pooled mean, the rank correlation
between fidelity and $\lambda^{\star}$ is negative in $8$ of $8$ worlds, mean
$-0.96$. It is not flat. We report the correlation rather than a monotonicity
count because the $\lambda$ grid has five points and ties at a grid node are
common; $7$ of $8$ worlds are also weakly monotone step by step.

\paragraph{The coarse endpoint is optimal only below the crossover band.}
Down to $\rho_{\Delta V}=0.4$, $\lambda=1$ --- discarding the critic's interior
entirely --- loses to the best interior $\lambda$ at every rung, in $8$ of $8$
worlds, by $0.142$, $0.125$, $0.119$ and $0.111$ AUC at $\rho_{\Delta V}=0.95$,
$0.8$, $0.6$ and $0.4$, every interval excluding zero. Below the band the order
reverses: $\lambda=1$ beats the best interior setting ($\lambda=0.75$) by $+0.029$
$[+0.010,+0.048]$ at $\rho_{\Delta V}=0.2$, in $5$ of $8$ worlds, and by $+0.187$
$[+0.105,+0.267]$ at $\rho_{\Delta V}=0.05$, in $8$ of $8$. The middle of the
ladder is where the endpoint comparison misleads most. At $\rho_{\Delta V}=0.4$ the
localized arm is equivocal ($+0.030$, $[-0.011,+0.075]$, $6$ of $8$ worlds
positive) and the coarse arm is null ($+0.004$, $[-0.031,+0.040]$), so the
two-arm comparison finds little to choose; $\lambda=0.75$ is unambiguous
($+0.116$, $[+0.069,+0.181]$, $8$ of $8$). At $\rho_{\Delta V}=0.2$ the localized
arm is harmful ($-0.232$, $[-0.317,-0.145]$, $0$ of $8$ worlds positive), and the
coarse arm --- now the optimum --- reaches $-0.011$, $[-0.054,+0.031]$, recovering
$95\%$ of that harm ($\lambda=0.75$ recovers $83\%$) but only to the level of
training with no critic at all. Stated as a crossing, tuning resolution lowers
the fidelity a critic must reach to beat critic-free training: interpolated per
world and paired against $\lambda=0$, the crossing falls by $0.051$
$[0.021,0.102]$ at $\lambda=0.25$, $0.095$ $[0.039,0.127]$ at $\lambda=0.5$ and
$0.106$ $[0.088,0.129]$ at $\lambda=0.75$ --- in $8$ of $8$ worlds at every
setting. These are medians of the per-world paired shifts; the median crossing
itself falls from $0.387$ at $\lambda=0$ to $0.259$ at $\lambda=0.75$. The coarse endpoint has no comparable
crossing: it stays close to critic-free training from $\rho_{\Delta V}=0.95$ down
to $0.2$ (pooled $+0.041$ to $-0.011$) and is already below it at the top rung in
two worlds.

\paragraph{What this does to the paper's claim.} It sharpens it and bounds it.
While fidelity is high, the prescription is not ``stop using the critic's
interior''; that is the $\lambda=1$ policy, and down to $\rho_{\Delta V}=0.4$ it
loses in every world. It is \emph{shorten the horizon over which you trust the
critic's interior}, by an amount that tracks fidelity. The crossing reported in
Section~\ref{sec:frontier}, where coarse overtakes localized between
$\rho_{\Delta V}=0.4$ and $0.2$, is real, but testing only two settings hides
what moves: the optimum, which travels from the interior to the coarse endpoint as
fidelity falls and reaches it below the crossover band. There the question is no
longer which $\lambda$ but whether to use the critic at all, and the answer is
bounded from above: at $\rho_{\Delta V}=0.2$ the best setting only ties
critic-free training, and at $\rho_{\Delta V}=0.05$ it still scores $-0.476$,
$[-0.557,-0.383]$, significantly worse than critic-free training in $8$ of $8$
worlds. When fidelity is that low, no setting of the dial is admissible, and the
finding of Section~\ref{sec:frontier} that such a critic should not be placed on
transitions at all is not something tuning can repair. The learned critic of
Section~\ref{sec:deltav}, at $\rho_{\Delta V}=0.106$, sits between those two
rungs: for it the recommendation is coarse credit or no critic, not a
retuned~$\lambda$.

\paragraph{Controls.} Every $\lambda<1$ column was run with the value error
kept off terminal and truncation cells (Appendix~\ref{app:setup}). The
$\lambda=1$ column reuses runs on the same seeds: it is the frozen coarse
arm of the persistence control, which the identity above makes the same estimator
(on spot checks, rerunning $\lambda=1$ through the GAE code reproduces its learning
curves exactly in $23$ of $24$ seed-cells, and to within $0.005$ AUC in the last,
where rounding differences diverge late in training). The $\lambda=0$ column is
the frozen localized arm of the persistence experiment.
Realised fidelity is matched across $\lambda<1$ within each rung to within $0.03$
on the mean (Table~\ref{tab:resolution}); the coarse-arm runs did not record it, but draw and
calibrate their error with the same code. Learning rate is selected per
$(\text{world},\rho_{\Delta V},\lambda)$ cell from the eight-point grid of Appendix~\ref{app:setup},
so no arm is handicapped by a step size tuned for another; $23$ of $240$ cells
selected the grid edge, and all $23$ are at $\rho_{\Delta V}=0.05$ and at the
lower edge of the grid ($7$ of them in the $\lambda=1$ column). At that rung the
interior arms barely learn (mean AUC at most $0.10$ for any $\lambda<1$) while
$\lambda=1$ reaches $0.29$, and the $-0.476$ result is read there, so these edge
cells do bear on a conclusion. The resolution optimum $\lambda^{\star}$ is the
argmax of the same evaluation-seed means it is then compared on, so the gaps
between $\lambda=1$ and the best interior setting carry a small selection bias in
the interior's favour; $\lambda=0$ is the per-world optimum at
$\rho_{\Delta V}=0.95$ in one world, which is why at high fidelity we claim only
the $\lambda=1$ side of the interior optimum. The $\lambda=0$ column runs the same
code path and seeds as the frozen localized arm and reproduces it exactly.

%% file: tab_comparators.tex
\begin{table}[t]\centering\small
\caption{The harmful regime under three comparators. The coarse arm shares the estimator, the objective and the optimizer with localized credit and does not divide by trajectory length, so it isolates temporal placement; it is unbiased (Table~\ref{tab:graddiag}). Per training iteration, harm is robust but \emph{not universal}: it reaches significance in 6 of 8 worlds against the clean comparator (negative in all 8) and 8 of 8 against the other two. At a common interaction budget the clean-comparator contrast at $0.05$ is significant in only 3 of 8 worlds on return (6 of 8 on success rate, but by only $0.06$ on average), while the critic-free contrast stays at 8 of 8 (Appendix~\ref{app:setup}). 100 paired seeds per cell; crossings are medians over worlds of the first rung at which the advantage stops being significantly positive.}\label{tab:comparators}
\begin{tabular}{lrrrr}\toprule
comparator & crossing & worse at $0.2$ & worse at $0.05$ & mean $\Delta$AUC at $0.05$ \\\midrule
critic-free outcome-level (primary practical) & 0.30 & 6/8 & \textbf{8/8} & -0.736 \\
coarse $R-\hat V(s_t)$ (same objective) & 0.20 & 6/8 & \textbf{6/8} & -0.241 \\
total-matched broadcast (mechanistic control) & 0.40 & 5/8 & \textbf{8/8} & -0.265 \\
\bottomrule\end{tabular}\end{table}

%% file: tab_structure.tex
\begin{table}[t]\centering\small
\caption{Error \emph{shape} at matched fidelity. $\kappa$ is the class-structured fraction of the value error; $\kappa=0$ is error drawn independently per state, $\kappa\to1$ a critic that mis-values a whole family of equivalent states together. $\rho_{\Delta V}$ is held fixed across $\kappa$ by per-iteration calibration (solved exactly on the realised batch for $\kappa>0$, by the variance formula for $\kappa=0$), and the realised value is reported so the comparison can be checked at matched realised fidelity rather than matched labels. Structure costs more than an equivalent amount of extra noise: at every rung the structured arm is significantly worse than the unstructured one in \textbf{8 of 8} worlds (a paired $\kappa{=}0.9$ versus $\kappa{=}0$ test, not shown; the right-hand columns count worlds significantly worse than critic-free training), and the crossing rises from $0.40$ to $0.70$ on the rung grid (interpolated $0.39$ to $0.77$, a doubling). $\rho_{\Delta V}=0.05$ is omitted: there $\mathrm{sd}(\delta)$ collapses once the policy turns deterministic, the calibration degenerates in over half of iterations, and realised fidelity drifts apart across $\kappa$, so the arms would not be comparable.}\label{tab:structure}
\begin{tabular}{lrrr rrr}\toprule
& \multicolumn{3}{c}{mean $\Delta$AUC vs critic-free} & \multicolumn{3}{c}{worlds significantly worse} \\
\cmidrule(lr){2-4}\cmidrule(lr){5-7}
$\rho_{\Delta V}$ (realised) & $\kappa{=}0$ & $\kappa{=}0.5$ & $\kappa{=}0.9$ & $\kappa{=}0$ & $\kappa{=}0.5$ & $\kappa{=}0.9$ \\\midrule
0.95 (0.96/0.95/0.95) & +0.182 & +0.167 & +0.145 & 0/8 & 0/8 & 0/8 \\
0.9 (0.93/0.90/0.90) & +0.177 & +0.151 & +0.105 & 0/8 & 0/8 & 0/8 \\
0.8 (0.85/0.81/0.81) & +0.161 & +0.105 & +0.025 & 0/8 & 0/8 & 0/8 \\
0.6 (0.65/0.64/0.64) & +0.135 & +0.023 & -0.153 & 0/8 & 0/8 & 7/8 \\
0.4 (0.48/0.46/0.45) & +0.030 & -0.220 & -0.466 & 1/8 & 8/8 & 8/8 \\
0.2 (0.24/0.23/0.25) & -0.232 & -0.622 & -0.730 & 7/8 & 8/8 & 8/8 \\
\midrule
median crossing & 0.40 & 0.60 & 0.70 & \multicolumn{3}{c}{---} \\
\bottomrule\end{tabular}\end{table}

%% file: tab_resolution.tex
\begin{table}[t]\centering\small
\caption{Credit resolution as a continuous dial. $\lambda$ is the GAE parameter at
$\gamma=1$: $\lambda=0$ is exactly the localized arm and, with value error kept off
terminal and truncation cells, $\lambda=1$ is exactly the coarse arm, so the two
placements compared in Section~\ref{sec:frontier} are the endpoints of this row.
Entries are $\Delta$AUC against the critic-free comparator, paired by seed and
averaged over the $8$ environments; the best $\lambda$ in each row is bold. Value
error is frozen and unstructured, so only resolution varies. Realised
$\rho_{\Delta V}$ is given as a range across $\lambda<1$ to show fidelity is matched
within the row (the $\lambda=1$ entries are the frozen coarse-arm runs on the same
seeds, which did not record it). $\lambda^{\star}$ moves toward coarse as fidelity
falls. Above the crossover band ($\rho_{\Delta V}\ge0.4$) it is interior and the
coarse endpoint loses to it in $8$ of $8$ worlds; at $\rho_{\Delta V}=0.95$ the
margin of $\lambda^{\star}$ over $\lambda=0$ ($0.0003$) is within noise. Below the
band ($\rho_{\Delta V}\le0.2$) $\lambda^{\star}$ reaches the coarse endpoint, which
ties critic-free training at $\rho_{\Delta V}=0.2$ and loses to it at
$0.05$.}\label{tab:resolution}
\begin{tabular}{lccccc c}\toprule
 & \multicolumn{5}{c}{credit resolution $\lambda$} & \\\cmidrule(lr){2-6}
$\rho_{\Delta V}$ (realised) & $0.0$ & $0.25$ & $0.5$ & $0.75$ & $1.0$ & $\lambda^{\star}$ \\\midrule
$0.95$ (0.96--0.97) & $+0.182$ & $\mathbf{+0.182}$ & $+0.179$ & $+0.156$ & $+0.041$ & $0.25$ \\
$0.8$ (0.84--0.85) & $+0.161$ & $\mathbf{+0.166}$ & $+0.159$ & $+0.145$ & $+0.041$ & $0.25$ \\
$0.6$ (0.64--0.66) & $+0.135$ & $+0.140$ & $\mathbf{+0.145}$ & $+0.141$ & $+0.026$ & $0.5$ \\
$0.4$ (0.45--0.48) & $+0.030$ & $+0.083$ & $+0.103$ & $\mathbf{+0.116}$ & $+0.004$ & $0.75$ \\
$0.2$ (0.22--0.25) & $-0.232$ & $-0.166$ & $-0.102$ & $-0.040$ & $\mathbf{-0.011}$ & $1.0$ \\
$0.05$ (0.05--0.06) & $-0.751$ & $-0.745$ & $-0.720$ & $-0.663$ & $\mathbf{-0.476}$ & $1.0$ \\
\bottomrule\end{tabular}\end{table}

%% file: tab_metrics.tex
\begin{table}[t]\centering\small
\caption{Fidelity of each estimator against a \emph{disjoint} 32-sample reference, 450 adjacent prefix pairs from 57 problems; 95\% intervals resample whole problems. Corrected values divide by the attenuation ceiling $\sqrt{\text{reliability}}$ implied by the reference's own split-half agreement. Both coefficients are reported because they differ substantially on these data; the synthetic ladder of Section~\ref{sec:frontier} is calibrated in Pearson, so the Pearson column is the one comparable to it.}\label{tab:metrics}
\begin{tabular}{lrrrrrr}\toprule
& \multicolumn{3}{c}{Pearson} & \multicolumn{3}{c}{Spearman} \\
\cmidrule(lr){2-4}\cmidrule(lr){5-7}
estimator & raw $r$ & 95\% CI & corrected & raw $\rho$ & 95\% CI & corrected \\\midrule
learned critic & 0.106 & [-0.004,+0.213] & 0.120 & 0.055 & [-0.036,+0.148] & 0.074 \\
MC K=4 & 0.481 & [+0.376,+0.575] & 0.543 & 0.360 & [+0.239,+0.480] & 0.485 \\
MC K=8 & 0.553 & [+0.433,+0.649] & 0.624 & 0.400 & [+0.284,+0.507] & 0.539 \\
MC K=16 & 0.645 & [+0.529,+0.737] & 0.728 & 0.433 & [+0.323,+0.541] & 0.582 \\
MC K=32 & 0.794 & [+0.704,+0.857] & 0.896 & 0.561 & [+0.455,+0.660] & 0.754 \\
\midrule
reference split-half & 0.645 & [+0.533,+0.724] & ceiling 0.886 & 0.382 & [+0.245,+0.512] & ceiling 0.743 \\
\bottomrule\end{tabular}\end{table}

%% file: tab_accounting.tex
\begin{table}[t]\centering\small
\caption{Data accounting for the critic measurement, fully reconstructable. Nine of the 320 drawn problems contribute no prefixes because \emph{both} of their independently sampled trajectories fell outside the 1--8 step filter; a further 42 problems contribute one trajectory rather than two, giving 580 retained trajectories from 640 sampled. Each retained prefix contributes up to two weighted datums (target YES with weight $\hat v$, NO with weight $1-\hat v$); prefixes with $\hat v\in\{0,1\}$ contribute one, which is why the datum count is below twice the capped prefix count.}\label{tab:accounting}
\begin{tabular}{lr}\toprule stage & count \\\midrule
problems drawn (uniform MATH L4--5, frozen seed) & 320 \\
trajectories sampled ($2$ per problem, independent) & 640 \\
trajectories retained (filter $1\le$ steps $\le 8$) & 580 \\
\quad problems contributing $\ge 1$ trajectory & 311 \\
\quad problems dropped (both trajectories filtered out) & 9 \\
prefixes generated (every step boundary of a retained trajectory) & 3124 \\
\quad fit split (254 problems) & 2568 \\
\quad evaluation split (57 problems, disjoint ids) & 556 \\
evaluation prefixes with full $K{=}64$ branches & 556 \\
adjacent prefix pairs used for $\rho_{\Delta V}$ & 450 \\
fit prefixes within the 1{,}600-token cap & 2533 \\
weighted critic training datums & 3373 \\
\bottomrule\end{tabular}\end{table}

%% file: sec4_deltav.tex
A critic that predicts \texttt{V(s)} well is not thereby useful for localization, which
consumes $V(s_{t+1}) - V(s_t)$. VinePPO~\citep{vineppo} established this for a PPO critic~\citep{schulman2017ppo}: ~65\% of
absolute value predictions within 0.05 and explained variance 0.7--0.9, yet
near-chance accuracy at ranking five alternative next steps. \textbf{We replicate that
split with an independent measurement protocol and place it on the axis of Section~3.}

\paragraph{Metric.} All fidelity figures in this paper are \textbf{Pearson}
correlations on adjacent-prefix value differences. This matters: the synthetic
ladder of Section~\ref{sec:frontier} is calibrated analytically in Pearson, and the
two coefficients are far apart on these data --- a ladder rung calibrated to
Pearson $0.4$ realises Spearman $0.156$. Reporting one against the other would
place the estimators on an axis they were not measured on. Spearman values are
given in Appendix~\ref{app:methods} for comparability with prior work.

\textbf{Protocol.} 3,124 prefixes from 2 independently sampled trajectories per problem
on a uniform MATH~\citep{hendrycks2021math} L4--5 population. The problem identifiers
are split before any branch label exists, and the 556 prefixes on the evaluation
side --- not all 3,124 --- receive 64 independent branch rollouts each, split into
32 \emph{estimate} and 32 \emph{disjoint reference} samples; the remaining 2,568
train the critic, each labelled by its own 8 branch rollouts. Table~\ref{tab:accounting} reconciles every count. No sample is shared between an
estimate and its reference. The reference's own reliability is measured by
split-half (Pearson $r=0.645$, Spearman--Brown 0.784), giving an \textbf{attenuation ceiling of
0.886} that no estimator can exceed against it. We report raw and
attenuation-adjusted values and call neither ground truth.

\textbf{Result.} For one LoRA critic, fit for 2 epochs on the fit split (254
problems; Table~\ref{tab:accounting}):

\begin{center}
\begin{tabular}{lr}
\toprule
quantity & value \\
\midrule
$\rho(V, V_{\mathrm{ref}})$ & \textbf{+0.519} [+0.306, +0.696] \\
\textbf{$\rho_{\Delta V}$} & \textbf{0.106} [-0.004,+0.213] \\
sign agreement on nonzero $\Delta V$ & 0.542 (chance 0.50) \\
Brier skill vs intercept-only & +0.267 \\
\bottomrule
\end{tabular}
\end{center}Intervals resample whole problems (57 clusters), since pairs and prefixes from one
problem share a trajectory and its reference draws; resampling pairs or prefixes as
independent instead gives $[-0.006,+0.221]$ for
$\rho_{\Delta V}$, essentially unchanged, but understates the $\rho(V)$ interval
almost threefold ($[+0.449,+0.586]$).
The critic has real skill on absolute value and none that is statistically
distinguishable from zero on transitions. The skill on $V$ is moderate rather
than large, and imprecisely measured (its lower bound is $0.31$): its mean absolute error on $V$ is $0.32$, and $\rho(V)$ is pooled
across $57$ problems, so part of it reflects problem difficulty, which a
predictor constant within each problem would also capture while scoring zero on
$\Delta V$; we do not report a within-problem $\rho(V)$. Monte-Carlo branch values on the same
prefixes reach $\rho_{\Delta V}$ = 0.481 (K=4), 0.553 (K=8), 0.645 (K=16), 0.794 (K=32);
attenuation-adjusted, 0.543 / 0.624 / 0.728 / 0.896.

\textbf{Mapping onto Section~3:} the critic's point estimate sits at $\approx$0.12 corrected --- inside the region where
Section~3 finds localized credit \emph{harmful} in the tabular worlds, though its interval reaches above the band's lower edge;
whether that frontier transfers to this setting is not tested (Section~\ref{sec:intro}). The MC estimates clear the upper
end of the observed crossover band at every $K$ --- \emph{but that band is the one
measured with unstructured error}, and which band applies depends on a property of
the MC estimator we did not measure. Against the structured ladder of
Section~\ref{sec:structure}, whose crossing is $0.772$ $[0.673,0.830]$, only
$K{=}32$ ($0.794$ raw) would clear, and $K{=}4$, $8$ and $16$ ($0.481$, $0.553$,
$0.645$) would sit below it. We do not claim the structured band is the right one
for MC: branch estimates are redrawn from the policy each iteration rather than
being a fixed function of state, so on the \emph{persistence} axis they sit at the
favourable end where we expect a learned critic to sit at the unfavourable one (an assumption, not a
measurement; Section~\ref{sec:criticshape}), and nothing
forces their errors to be shared across states the way a generalising model's are.
But that is an argument, not a measurement, and the honest statement is that these
operating points are located on the fidelity axis only. Placing them requires
measuring the error shape of the MC estimator itself, which is the same
measurement Section~\ref{sec:implications} asks the field to report and which we
were unable to make for our own critic.

\paragraph{Does the critic become admissible at a coarser grain?}
Section~\ref{sec:resolution} says that as fidelity falls the best credit moves to a
coarser resolution, and that at the two rungs bracketing this critic's fidelity
it has reached the coarse endpoint, which at best ties critic-free training. A related question is about this
critic, and it is testable without retraining anything: if its error is
concentrated at the one-step scale, its $\rho_{\Delta V}$ should rise as the gap
widens. We recomputed it over $k$-step prefix gaps on the same evaluation
trajectories, same disjoint reference, same metric. At $k=1$ this reproduces the
published point estimates exactly ($\rho_{\Delta V}=0.106$, $\rho(V)=0.519$; the $k$-step
intervals below are pair-level, so at $k=1$ slightly narrower than the problem-level
headline interval), which is
the check that the offline path agrees with the sampler-based one.

The trend is in the predicted direction and does not get anywhere. Pearson
$\rho_{\Delta V}$ reads $0.106$, $0.102$, $0.130$, $0.159$ at $k=1,2,3,4$ and
Spearman $0.055$, $0.045$, $0.162$, $0.177$, but \textbf{every interval contains
zero} --- $[-0.002,+0.212]$ at $k=1$ widening to $[-0.019,+0.302]$ at $k=4$ --- and
the pair count falls from $450$ to $145$ as the gap grows, so power falls exactly
where the estimate improves. We therefore report a direction, not an effect: on
this critic, coarsening the grain as far as the data allow does not reach a
resolution at which its transition estimates become usable. That is consistent
with Section~\ref{sec:resolution}, where even the best $\lambda$ cannot rescue
the lowest fidelity rung, and it is the reason the recommendation there, for a
critic this weak, is coarse credit or no critic. It is also a measurement any practitioner can run on their own critic
for the cost of re-pairing prefixes they have already branched.

\textbf{Why the disjoint split matters.} Had the K=32 estimate shared half its samples
with the reference, its Spearman $\rho$ would read \textbf{+0.732 instead of
+0.561} --- an inflation of $+0.171$. (These two are Spearman values, the pair on
which the overlap effect was measured; the Pearson figures reported elsewhere in
this paper are $0.794$ raw and $0.896$ attenuation-adjusted. We give the Spearman
pair here rather than silently converting it.) Fidelity numbers computed by nested subsampling of a single sample pool
are not comparable to these.

\subsection{Where this critic sits on the shape axis}\label{sec:criticshape}

Section~\ref{sec:structure} argues that fidelity alone does not determine what an
estimator costs, and Section~\ref{sec:implications} asks practitioners to report
the shape of their critic's error. It would be poor form to recommend a
measurement and not perform it, so we place this critic on that axis too. The
result should be read as an indication rather than as an estimate of $\kappa$;
the caveats below are not boilerplate and we state them before the number.

\paragraph{The obvious statistic is the wrong one.} The natural analogue of
$\kappa$ is the share of the critic's error that is common to states it treats
alike, and problem identity is the available proxy for a class: two prefixes of
the same problem share the statement and most of their tokens. Measured as a
one-way intraclass correlation of the error across problems, that share is
\textbf{0.855} $[0.76,0.91]$ for the critic, against $-0.019$ $[-0.06,+0.02]$ for
a Monte-Carlo estimator on the same prefixes whose error is sampling noise and
must therefore read zero.

That number is not evidence of the harmful shape, and reading it as such would
invert the finding. Error that is constant within a trajectory \emph{cancels
exactly} in $\delta_t = \hat V(s_{t+1}) - \hat V(s_t)$. Problem grain is coarser
than any single transition, so error shared at that grain largely cancels rather
than accumulating. Structure was harmful in Section~\ref{sec:structure} precisely
because the classes there are fine --- 47 classes over 360 states, with $22$--$31\%$
of visited transitions crossing a boundary (mean $26\%$ over the eight worlds) --- so the error lands \emph{on} the
transitions instead of around them. Grain, not sharing, is what makes structure
bite.

\paragraph{The statistic that does correspond, and why it also fails.} What
matters is how the error is distributed \emph{in $\delta$}: spread across
transitions, or concentrated on a few. We measured the share of total squared
$\delta$-error carried by the largest $30\%$ of transitions --- $0.30$ for error
spread evenly, approaching $1$ as it concentrates --- against tabular arms whose
$\kappa$ is known by construction. The critic reads $0.903$ $[0.871,0.925]$
(cluster bootstrap over problems), the tabular $\kappa=0.9$ arm $0.876$--$0.889$,
the $\kappa=0$ arm $0.774$--$0.787$, and Gaussian error $0.783$ at this sample
size. Read naively that places the critic at the unfavourable end.

\textbf{Two controls show the statistic is measuring something else.} The
concentration of the \emph{reference} $\delta$ itself is $0.985$, and a null
critic that is constant within each problem --- which predicts nothing at all ---
also scores $0.985$. Both are \emph{higher} than the learned critic's $0.903$.
The statistic is dominated by how sparse true transition values are in this
corpus, not by how the critic's error is structured, and on this scale a critic
that does nothing outscores the real one.

The comparison to the tabular arms was also not like-for-like. There the error is
noise \emph{added} to a known $\delta$ and independent of it. Here
$\rho(\hat\delta,\delta)=0.114$ --- the headline $0.106$ re-measured on the same
$450$ transitions against the wider reference this analysis uses, $56$ rollouts
per prefix rather than the protocol's $32$, which attenuates the correlation
less; the estimate side is unchanged and the two sides remain disjoint --- so the
error is dominated by the missing signal,
$\eta \approx -\delta$, and inherits $\delta$'s own concentration rather than
reporting any property of the critic.

\textbf{We therefore withdraw the conclusion.} We do not have a measurement
placing this critic on the shape axis, in either direction. What survives is the
fidelity coordinate, $\rho_{\Delta V}=0.106$, and the negative methodological
result: the two statistics that look like natural analogues of $\kappa$ --- the
intraclass correlation of the error, and its concentration in $\delta$ --- are
each confounded, the first by grain and the second by the sparsity of the target.
We report this at length because Section~\ref{sec:implications} asks the field to
measure error shape, and anyone who takes that up will reach for one of these two
statistics first.

\paragraph{What a valid measurement would need.} It would have to group states by
the estimator's own representation rather than by problem identity, at a grain
comparable to the transitions being scored rather than coarser than all of them,
and it would have to be normalised against the concentration of the target so
that a null estimator scores at the floor rather than at the ceiling. We have not
built one, and we do not claim the tabular $\kappa$ transfers to a neural critic
without it.

\begin{figure}[t]\centering
\includegraphics[width=0.78\textwidth]{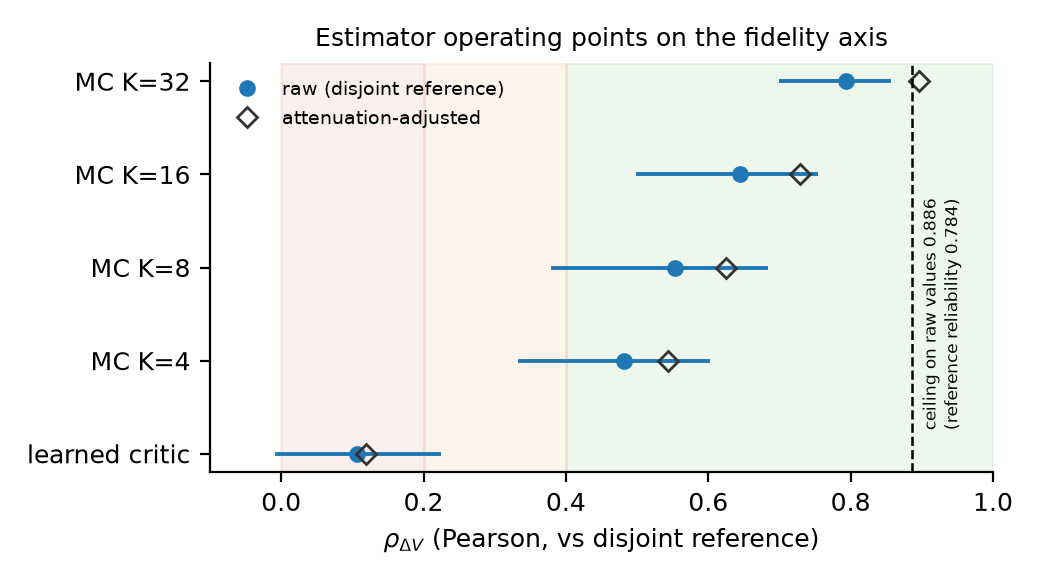}
\caption{Measured estimator operating points on the fidelity axis, raw against a
disjoint reference (filled) and corrected for reference reliability (open). The
dashed line is the attenuation ceiling implied by the reference's own split-half
reliability; no \emph{raw} correlation against this reference can exceed it, while a
corrected value (raw divided by the ceiling) can, as $K{=}32$ does. Shaded bands are
the unstructured-error regions of Section~\ref{sec:frontier}: harmful below
$\rho_{\Delta V}=0.2$, transition from $0.2$ to $0.4$, useful above
$0.4$.}\label{fig:ops}
\end{figure}

\begin{figure}[t]\centering
\includegraphics[width=0.92\textwidth]{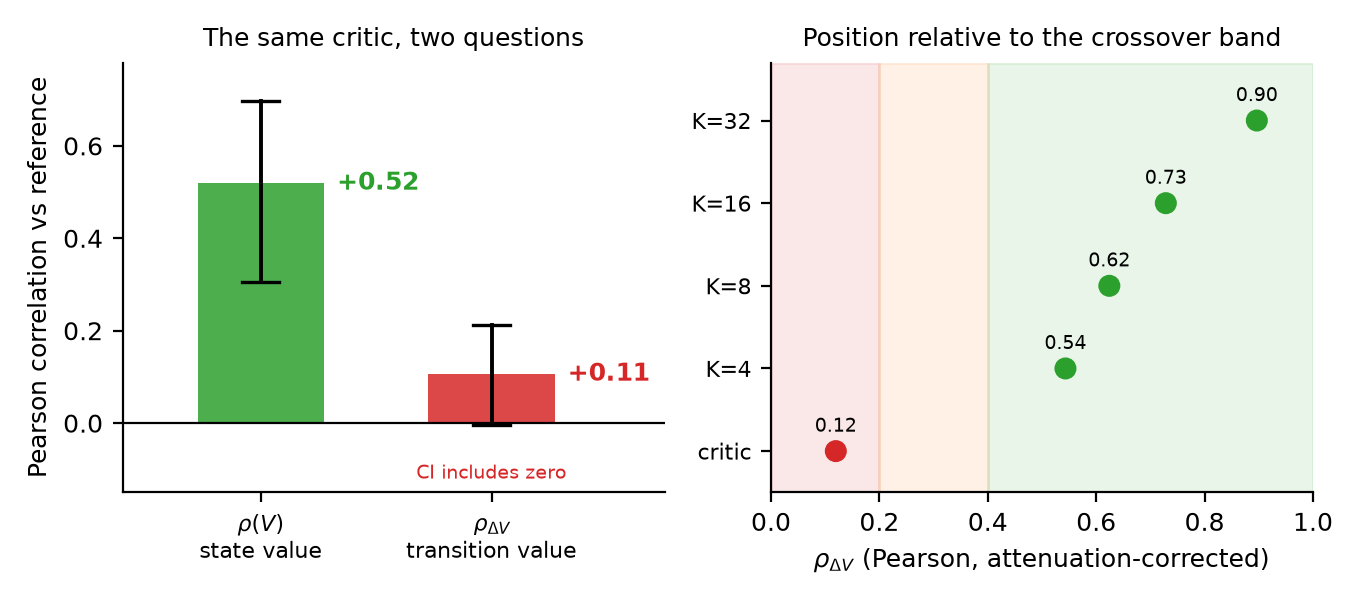}
\caption{\textbf{Left:} the same critic evaluated two ways. State-value
correlation is moderate (pooled across problems); transition-value correlation has a confidence interval
containing zero; error bars are problem-level 95\% intervals (cluster bootstrap
over problems), as in the text.
\textbf{Right:} where each estimator falls relative to the
frontier of Section~\ref{sec:frontier}, attenuation-corrected. The critic's point
estimate sits in the region where localized credit is harmful in the tabular worlds
(whether that frontier transfers is untested); every Monte-Carlo
setting clears the upper end of the band measured with unstructured error, but
only $K{=}32$ would clear the structured crossing ($0.77$).}\label{fig:split}
\end{figure}

\paragraph{Policy and critic: full specification} Trajectories and branch
rollouts are generated by the \emph{untuned} base model
\texttt{Qwen/Qwen3-8B} --- no RL fine-tuning intervenes between the policy
measured here and the policy the critic is evaluated against, so the branch
estimates are on-policy for the distribution the prefixes were drawn from. The
critic shares that base model; the
critic is a LoRA head of rank 32 trained for 2 epochs at learning rate $10^{-4}$
with Adam, on 3{,}373 weighted datums. $V_\phi$ is read as a YES/NO probe: each
prefix contributes two datums, target YES with weight $\hat v$ and NO with weight
$1-\hat v$, so cross-entropy is minimised at $P(\text{YES})=\hat v$ without the
variance a sampled hard target would add. Rollouts use temperature $1.0$, top-$p$
$1.0$, at most 1{,}536 tokens, stopping at \texttt{</answer>}. The training target $\hat v$ of a
fit prefix is the fraction of $8$ independent branch rollouts from that prefix,
drawn from the same base model with the same settings, that reach a correct
answer; the $64$-rollout labels exist only on the evaluation side.

\paragraph{Population and prefixes} Problems are drawn \emph{uniformly} from MATH
train levels 4--5 under a frozen seed; no difficulty stratification is applied.
Each problem contributes two \emph{independently sampled} trajectories --- separate
backend requests with distinct member seeds --- and duplicates are kept rather than
filtered, since natural duplication is part of the policy distribution. The
realised duplicate rate was $0/320$. Prefixes are every step boundary of a kept
trajectory, for trajectories of 1--8 steps; mean prefix length 506 tokens
(maximum 1{,}949).

\paragraph{Split, and the absence of leakage} Problem identifiers are split
fit/eval and \textbf{frozen before any branch label is generated}: 254 problems
(2{,}568 prefixes) for fitting, 57 problems (556 prefixes) for measurement, with
\textbf{zero problem-identifier overlap}. Splitting by problem rather than by
prefix keeps whole trajectories on one side, so no prefix from a measured
trajectory --- nor any sibling prefix of it --- appears in critic training.

\paragraph{Correctness and malformed generations} A rollout is correct if the
content of its \texttt{<answer>} tag matches the reference after normalisation of
LaTeX boxing and whitespace. Generations that fail to parse are scored as
incorrect, matching the training pipeline, which applies no format penalty.
\textbf{11.3\% of rollouts were malformed, accounting for 26.8\% of validation
failures}; this is reported rather than filtered, and it means some measured
difficulty is format rather than mathematics (Section~\ref{sec:limits}).

\paragraph{Reference construction} Each evaluation prefix receives 64 independent
branch rollouts, split into 32 used for the $K$-ladder estimates and 32 held out as
the reference, itself split 16/16 for reliability. No sample is shared between an
estimate and its reference; the inflation from sharing is quantified above.

%% file: sec5_horizon.tex
\textbf{The requirement.} For credit assignment to be a real problem, terminal outcome
must not identify local action quality. In deterministic chain worlds it does --- a
good action always advances, so ``took the good action'' and ``succeeded'' correlate
almost perfectly, and critic-free GRPO solves every cell within two iterations.
We report this as a construction requirement because it disqualified three
environment families before one passed.

\textbf{Construction.} Stochastic-transition MDPs with overlapping consequences: at a
pivotal state the good action advances with probability 0.75, others with 0.35,
and failure costs position rather than terminating. Horizon \texttt{H} and nominal
decision density are independent construction inputs. Decision points are defined
exactly as $\max_a Q^*(s,a) - \min_a Q^*(s,a) > 0$ on known dynamics --- not estimated.

\textbf{Ambiguity gate (measured before any credit comparison).} P(success | good
action) = 0.53--0.60 vs P(success | bad action) = 0.35--0.49; 99--100\% of successful
trajectories contain at least one bad pivotal action; 86--100\% of failed
trajectories contain at least one good one.

\textbf{Result.} Exact-\texttt{V} localized credit versus critic-free GRPO, 20 seeds per cell,
LR swept per arm, scored at matched total interactions. The learning rate is
selected on final success over a seed block disjoint from the $20$ evaluation
seeds, and intervals use an unpaired standard error although the arms share seeds
(the paired intervals give the same counts; exact-$V$ column of
Table~\ref{tab:stochladder}):

\begin{center}
\begin{tabular}{lrr}
\toprule
H & exact-V $\Delta$AUC & relative to H=8 \\
\midrule
8 & +0.0214 & 1.0$\times$ \\
16 & +0.0307 & 1.4$\times$ \\
32 & +0.0666 & 3.1$\times$ \\
64 & \textbf{+0.1108} & \textbf{5.2$\times$} \\
\bottomrule
\end{tabular}
\end{center}The density-averaged gain is monotone in horizon (the $d=0.125$ series alone dips from $+0.014$ at $H=8$ to $+0.009$ at $H=16$), significant in 11 of 12 cells (all but $H=8$, $d=0.125$,
where critic-free training already reaches $0.97$). Each cell is tested
against zero; the trend across horizons is not tested separately, and the
$5.2\times$ is a ratio of point estimates over a small, ceiling-compressed
denominator, without an interval.

\textbf{The injected-noise ladder in this family.} The same
stochastic grid also ran the $\rho_{\Delta V}$ ladder
(Table~\ref{tab:stochladder}, Appendix~\ref{app:setup}). There the threshold does
not carry over unchanged: at $\rho_{\Delta V}=0.2$ localized credit is still
significantly better than critic-free training in 7 of 12 cells, including all
three at $H=64$, and significantly worse in one ($H=8$); the crossing lies below
the bottom of the ladder in 6 of 12 cells, against a median of $0.30$ in the
tabular worlds of Section~\ref{sec:frontier} (there measured as return per iteration;
at a common interaction budget, the endpoint used here, the tabular crossing is $0.20$--$0.30$). The effects are small ($+0.026$
mean $\Delta$AUC at $0.2$) and compressed by a ceiling (critic-free success
$0.77$--$0.97$), so we read this as evidence that the crossing depends on the environment
family, not as a second estimate of it.

\textbf{What we do not claim.} Realized decision density became correlated with horizon
(r = -0.543): at long horizons the exact Q-spread at early states falls below
double precision, because a doomed state's action choice genuinely stops
mattering. We therefore report \textbf{no independent density effect} and carry horizon
as the only regime axis.

\begin{figure}[t]\centering
\includegraphics[width=0.58\textwidth]{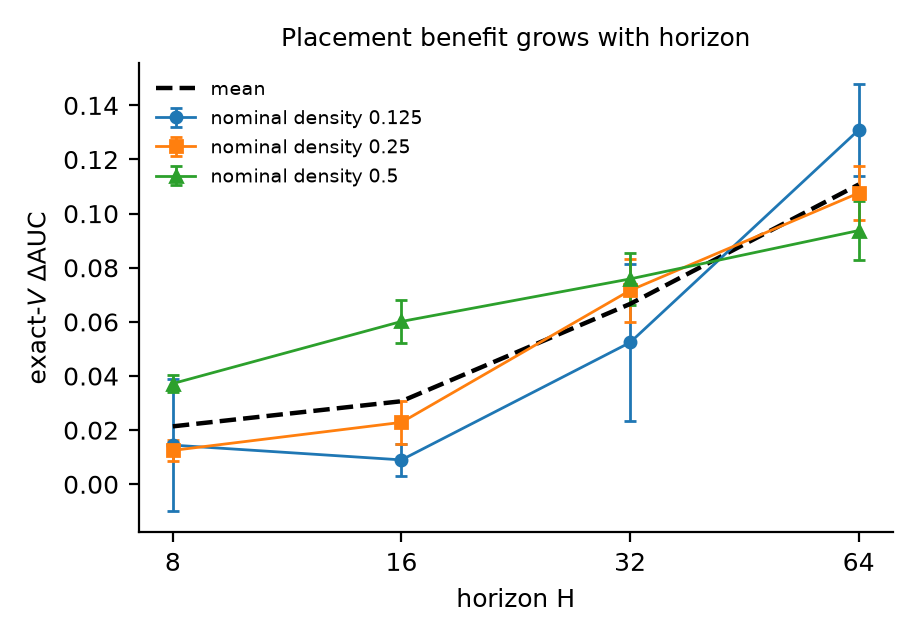}
\caption{Benefit of exact localized credit against horizon. Marker style denotes
nominal decision density, which is \emph{not} treated as an independent factor:
realized density correlates with horizon at $r=-0.543$.}\label{fig:horizon}
\end{figure}

%% file: sec6_cost.tex
Sections 3--5 price the benefit. This section prices the signal.

\textbf{Accounting.} Every curve is indexed by \textbf{total interactions} = policy-training
rollout steps + every branch-rollout step spent estimating values. Iterations are
not used as a denominator: an MC arm buys its values with environment interactions
a critic-free arm never spends, and matching on iterations hands it those for free.

\textbf{Result.} Total interactions to reach 80\% success, averaged over density cells
(per cell the penalty spans $2.3$--$54.2\times$):

\begin{center}
\begin{tabular}{lrrr}
\toprule
H & critic-free & best MC & penalty \\
\midrule
8 & 954 & 3,009 & 3.2$\times$ \\
16 & 3,347 & 27,928 & 8.3$\times$ \\
32 & 12,517 & 179,270 & 14.3$\times$ \\
64 & 40,376 & 1,200,293 & \textbf{29.7$\times$} \\
\bottomrule
\end{tabular}
\end{center}\textbf{A break-even K exists in 0 of 12 cells.}

\textbf{Stated precisely, because an unscoped version would be false.} VinePPO reports
that MC branching \emph{does} repay its cost --- 1.51--3.0$\times$ less wall-clock than PPO. Our
comparison differs in three ways, and all three matter: our baseline is
\textbf{critic-free} GRPO rather than PPO with a learned critic; our axis is
\textbf{environment interactions} rather than wall-clock; and we branch from \textbf{every
visited state} rather than at selected boundaries. The claim we support is
therefore: \emph{broad branch estimation does not repay its interaction cost against a
critic-free baseline in these worlds}, where critic-free training reaches the
target quickly at short horizons, so any estimator that spends extra rollouts
every iteration starts at a structural disadvantage (Section~\ref{sec:limits}).

\textbf{On the shape of the result.} The benefit grows 5.2$\times$ across the horizon range (a ratio of point estimates)
and the cost penalty grows 9.4$\times$ --- 1.82$\times$ faster, which is not a dramatic
divergence and we do not present it as one. The decisive quantity is the \textbf{level}:
a 3.2--29.7$\times$ interaction penalty at every horizon, against a mean benefit that
never exceeds +0.111 AUC (+0.131 in the best single cell). Longer horizons make localized credit more valuable and
simultaneously more expensive to supply, and in these worlds the second effect
dominates at every point measured.

\textbf{What would change this.} Branching from every visited state is faithful but
profligate. Selective branching, amortized value models, or any estimator reaching
the upper end of the observed crossover band at sublinear branch cost would move the frontier. We did not test
one, and the result should not be read as a claim about value estimation in
general.

\begin{figure}[t]\centering
\includegraphics[width=\textwidth]{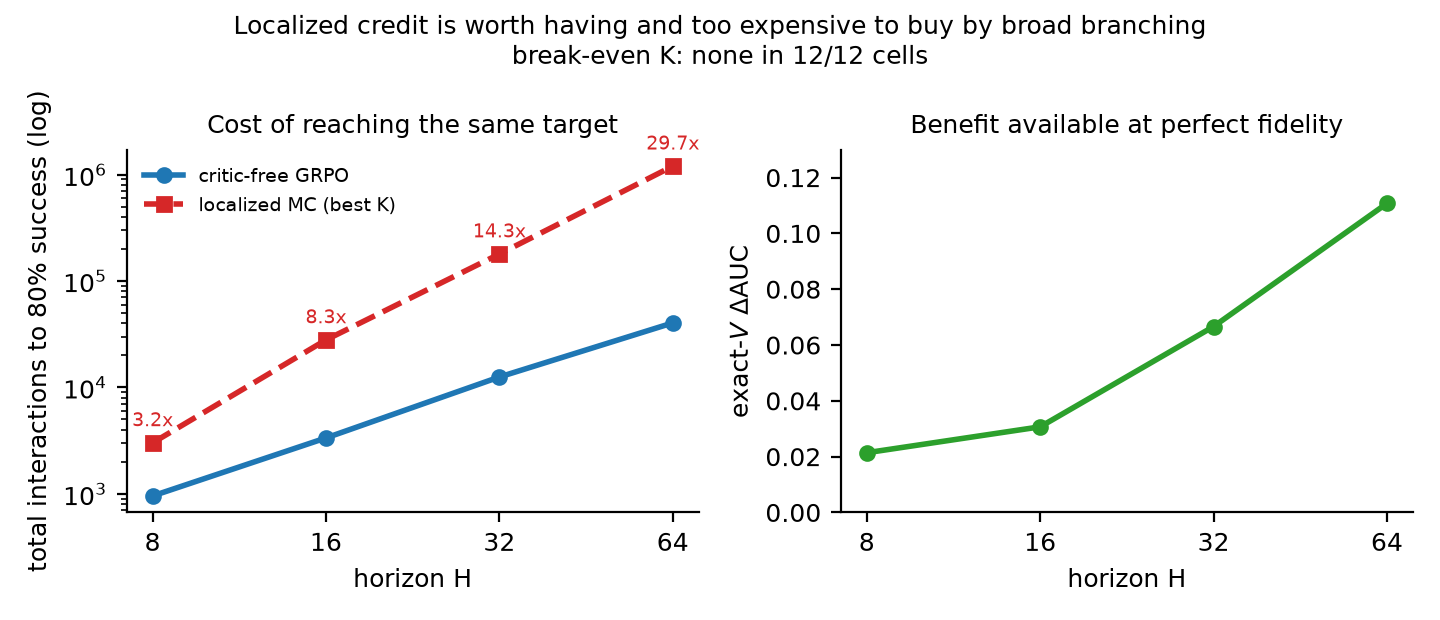}
\caption{\textbf{Left:} total interactions to reach the same performance,
critic-free versus the best Monte-Carlo variant, with the multiple annotated.
\textbf{Right:} the benefit available at perfect fidelity. Break-even K exists in
none of the 12 regimes.}\label{fig:cost}
\end{figure}

%% file: sec7_implications.tex
The results assemble into one design rule with six consequences.

\paragraph{The rule} Credit resolution should be matched to estimator fidelity,
not to intuitions about signal density. The temporal resolution of credit should
not exceed the resolution of the estimator that supplies it --- where
\emph{resolution} is a property of the error's shape and not only of its size.

\textbf{Do not buy fine-grained credit on the strength of a value model's \texttt{V(s)}
accuracy.} The quantity that governs localization is $\Delta V$, the two can diverge
sharply, and the one critic we measured (254 training problems, 2 epochs) has a
$\rho_{\Delta V}$ confidence interval that includes zero while its
Brier skill over an intercept-only baseline is a healthy $+0.267$. A critic that looks
well-calibrated on states can still fall below the resolution its intended credit
scheme requires --- and establishing that it does not requires measuring
$\rho_{\Delta V}$, not $\rho(V)$.

\textbf{Treat resolution as a dial to tune, not a binary to choose --- until
fidelity falls below the crossover band.} The practical form of the rule is a
hyperparameter that already exists in most implementations.
Section~\ref{sec:resolution} sweeps GAE's $\lambda$ at $\gamma=1$, whose endpoints
are exactly the two placements this paper has been comparing, and finds the pooled
optimum strictly interior at every fidelity down to $\rho_{\Delta V}=0.4$ (at the
top rung only marginally ahead of $\lambda=0$). There, the common reaction to an
unreliable critic --- fall back to whole-episode returns with the critic as a
state baseline only, $\lambda=1$ --- is not
the best available response: it loses to the best interior setting at every such
fidelity in $8$ of $8$ worlds, by $0.11$--$0.14$ AUC. Below the band the optimum
reaches $\lambda=1$, and then the dial has nothing left to give: coarse credit
ties critic-free training at $\rho_{\Delta V}=0.2$ and loses to it by $0.48$ at
$0.05$. So a critic suspected of being weak should have its fidelity measured
first (next paragraph). Above the band, raise $\lambda$ to shorten the horizon over
which its interior is trusted; below it --- where the point estimate of our own
learned critic sits --- use coarse credit or drop the critic. This also means the
two-arm experiments common in this literature, ours included, can misreport the
available gain: above the band, the endpoint that wins is not the setting one
should ship.

\textbf{Measure the fidelity you actually have, on the task you actually run.} The
protocol is cheap relative to a training run: adjacent-prefix branch estimates
with a \emph{disjoint} reference and split-half reliability. Estimates that share
samples with their reference are inflated --- by $+0.171$ in our data, see
Appendix~\ref{app:methods} --- and are not comparable across papers.

\textbf{But do not treat $\rho_{\Delta V}$ as sufficient either.} This is the
consequence we would most like to see acted on, and it qualifies the advice above.
Section~\ref{sec:structure} shows two estimators reported at the same
$\rho_{\Delta V}=0.6$ differing by $0.29$ AUC and by whether they help at all,
according to a property nobody currently reports: whether the error is shared
across states the estimator treats alike. A number that cannot separate a helpful
estimator from a harmful one is not a sufficient acceptance test. Alongside
$\rho_{\Delta V}$ we suggest reporting, at minimum, \textbf{how much of the error
variance is common to states the model treats as similar}, since that is the axis
on which the crossing doubled. It is measurable with the same branch estimates:
group states by the estimator's own representation and compare within-group to
between-group error variance. We do not claim our bisimulation-class mixture is
the right parameterisation of that axis for a neural critic --- only that the axis
exists, that it dominates the one the field does report, and that it is cheap to
look at. We attempted it on our own critic and \textbf{failed}:
Section~\ref{sec:criticshape} reports two natural candidate statistics, shows
that each is confounded --- one by the grain at which error is shared, one by the
sparsity of the target --- and withdraws the conclusion. We report the failure in
full, because both are the statistics a reader would reach for first, and because
it bounds what we are asking for: the axis is real and it dominates the one the
field reports, but we have not yet supplied a valid way to measure it on a neural
critic.

This also sharpens the warning above rather than replacing it. A critic that is
weak on $\Delta V$ is a problem; a critic that is weak on $\Delta V$ \emph{in a
structured way} is a worse problem, and we expect the structure is not incidental
to how it was trained. Generalisation across states is the objective of fitting a
value model, and shared error across states is plausibly the same property
observed from the other side --- an argument we could not confirm by measurement
(Section~\ref{sec:criticshape}).

\textbf{Expect the case for localization to strengthen with horizon and the cost to
strengthen at least as fast.} In our worlds the benefit grew 5.2$\times$ across the
horizon range and the interaction penalty 9.4$\times$ (ratios of point estimates). The practical consequence is not
that localized credit is a bad idea, but that \textbf{broad branching is the wrong way
to pay for it}: the viable target is an estimator reaching the upper end of the observed crossover band at
sublinear branch cost --- selective branching, amortization across states, or reuse
of already-sampled trajectories.

\textbf{Report cost on the axis the method spends.} Wall-clock and iteration counts
both hide branch expenditure; environment interactions do not.

%% file: sec8_limitations.tex
\begin{enumerate}
\item \textbf{All causal results come from controlled finite MDPs.} No LLM-scale
training result establishes the same quantitative frontier. The LLM measurements
establish estimator \emph{operating points}, not the frontier itself.

\item \textbf{The error model remains a modelling choice, even with two of its
axes measured.} We vary persistence (across iterations) and structure (across
states) and report both, but $\varepsilon$ is still Gaussian, and bisimulation
class is only one way an error can be shared between states. A real critic's
errors are correlated by feature similarity, which classes approximate but do not
equal. The ladder also reaches low fidelity by \emph{adding} large error
($\sigma\approx14\,\mathrm{sd}(\delta)$ at $\rho_{\Delta V}=0.05$), whereas the learned
critic's error is dominated by \emph{missing} signal ($\eta\approx-\delta$,
Section~\ref{sec:criticshape}): equal correlation, different error, which is one
more reason the critic's position against the tabular band is an assumption rather
than a measurement. The two axes we measure both move the frontier the same way, so results
under i.i.d., unstructured error should be read as the favourable end of a range
whose unfavourable end we have not reached.

\item \textbf{The structure result omits $\rho_{\Delta V}=0.05$.} At that rung
$\mathrm{sd}(\delta)$ collapses once the policy becomes deterministic, the exact
calibration degenerates in over half of iterations, and realised fidelity drifts
apart across $\kappa$ ($0.012$, $0.076$, $0.160$), so the arms are not
comparable. The six rungs reported calibrate to within $0.07$ of target at every
$\kappa$ and their realised values are given in Table~\ref{tab:structure}.
Degenerate-calibration rates are $0$ at $\kappa=0$ and $5$--$25\%$ at
$\kappa>0$; in those iterations the variance formula is substituted and the
count is recorded rather than absorbed. Restricting the comparison to runs in
which \emph{neither} arm ever fell back --- $96\%$ of seeds at
$\rho_{\Delta V}=0.95$ falling to $49\%$ at $0.2$ --- moves the structure
effect \emph{away} from zero at every rung ($-0.038$, $-0.075$, $-0.144$,
$-0.360$, $-0.587$, $-0.508$ against $-0.037$, $-0.072$, $-0.136$, $-0.288$,
$-0.495$, $-0.498$), still significant in $8$ of $8$ worlds at every rung
(at $0.2$ only $49\%$ of seeds remain). The fallback
attenuates the effect rather than manufacturing it. This is a sensitivity check
and not an unbiased estimate: conditioning on the number of degenerate
iterations selects on a quantity the arms do not share, and at the lowest rung
it discards most of the sample.

\item \textbf{The error's partition and the policy's partition are the same
object, and we can only partly separate them.} A $\kappa>0$ error is
shared over the bisimulation classes, which are \emph{also} what the policy
shares parameters over. So ``structured error is harmful'' is confounded with the
narrower ``error aligned with the sets of states the policy cannot distinguish is
harmful''. The clean separation --- a per-state policy, leaving the error
structure untouched --- is \textbf{not available in these worlds}: a per-state
policy never solves any of them, returning exactly $0.000$ at every learning rate
up to $45{,}875$ and at up to $60\times$ the interaction budget ($1{,}500$
iterations $\times$ $256$ episodes). Without parameter sharing the agent must
rediscover the goal separately from each state, so outcome-only training never
observes a success to learn from, and arms that all sit at zero distinguish
nothing. We report this as an unavailable experiment, not as a null.

What we can run keeps the policy on the classes and shuffles the partition the
\emph{error} is shared over: the same number of groups and the same group sizes,
with states reassigned at random. Against the same comparator over 8 worlds and
4 rungs, de-aligning recovers $+0.038$, $+0.044$, $+0.020$ and $+0.012$ AUC at
$\rho_{\Delta V}=0.8$, $0.6$, $0.4$ and $0.2$ --- that is, $28\%$, $15\%$, $4\%$
and $2\%$ of the structure effect at those rungs. \textbf{Between $72$ and
$98\%$ of the harm survives breaking the alignment, and the surviving share
rises as fidelity falls}, so alignment explains least where the effect is
largest. Those percentages are moreover an \emph{upper} bound on what alignment
contributes, because shuffling does not only de-align: a random partition has no
reason to respect the dynamics, and it nearly doubles the fraction of transitions
that cross a group boundary (mean $0.26 \to 0.43$ over the eight worlds). More crossings means less
exact cancellation and a more evenly spread error, which independently predicts
less harm, so part of the recovered AUC is the crossing rate rather than the
de-alignment. The structure result should accordingly be read as established
\emph{in these worlds}, with alignment contributing a minority of it.

\item \textbf{Pure class-structured error is not a runnable condition, and the
reason is substantive.} At $\kappa=1$ the error cancels exactly on every
within-class transition, so its effect depends on how often the policy crosses a
class boundary --- which changes as the policy learns. Once a policy settles onto
a within-class path, class-level error stops degrading $\delta$ at all
($\mathrm{sd}(\delta)$ to $10^{-35}$, no attainable $\sigma$). The mixture exists
to keep fidelity controllable; it also means the $\kappa\to1$ limit is not simply
``more of the same'' and we do not extrapolate to it.

\item \textbf{The crossing is environment- and comparator-specific}, a measured property of the
worlds tested rather than a universal constant.

\item \textbf{Realized decision density became partially correlated with horizon}
($r=-0.543$, condition number 1.838) in the stochastic regime, because at long
horizons the exact $Q$-spread at early states falls below double precision. No
independent density effect is claimed; horizon is the only regime axis carried.

\item \textbf{Broad Monte-Carlo branching is one value-estimation strategy.}
Branching from every visited state is faithful but expensive. Selective branching,
amortized value models, or better critics could change the economics, and none was
tested.

\item \textbf{Ceiling compression} at high fidelity means placement effects there
are lower bounds, not point estimates.

\item \textbf{The reference estimator is noisy} (split-half reliability 0.784,
attenuation ceiling 0.886). Operating points are reported raw and
attenuation-corrected; neither is called ground truth.

\item \textbf{Generation-quality confound}: 11.3\% of LLM rollouts were malformed
and accounted for 26.8\% of validation failures, so some measured ``difficulty'' is
format rather than mathematics.

\item \textbf{The learner-difficulty gate passed only marginally} in the stochastic
grid (baseline AUC 0.77--0.97 against a preferred 0.4--0.8 band), so effect sizes
there are compressed. It also biases the cost comparison against Monte-Carlo
estimation: where critic-free training reaches the 80\% target within a few
iterations, as it does at short horizons, an estimator that spends extra rollouts every iteration can hardly
break even, so the $0$ of $12$ break-even result is specific to this difficulty
setting.

\item \textbf{$K=32$ was omitted} from the economics ladder on cost grounds; the
argument that it is dominated is reasoning, not measurement.

\item \textbf{The $\lambda$ grid is coarse.} Section~\ref{sec:resolution} locates
$\lambda^{\star}$ on five grid points, so it is reported to a precision of
$0.25$ and ties at a node are common --- which is why we report the rank
correlation between fidelity and $\lambda^{\star}$ ($8$ of $8$ worlds negative,
mean $-0.96$) rather than a step-by-step monotonicity count ($7$ of $8$). The
direction of movement is established; the functional form of
$\lambda^{\star}(\rho_{\Delta V})$ is not, and the data do not support
interpolating one. In particular they do not locate where between
$\rho_{\Delta V}=0.4$ and $0.2$ the optimum reaches $\lambda=1$, nor establish that
it would stay interior above that point under a finer grid, structured error, or a
non-tabular policy.

\item \textbf{The resolution sweep uses unstructured frozen error only.} It
therefore varies resolution cleanly, but it does not tell us how
$\lambda^{\star}$ responds to the error property that
Section~\ref{sec:structure} identifies as the more damaging one. The two
experiments vary one factor each and were not crossed.

\item \textbf{Three environment families were discarded} before one passed the
gates. The surviving family was not pre-registered in its final form, though the
gates it had to pass were declared before it was built.
\end{enumerate}

%% file: sec9_related.tex
We organise the lineage into four streams and position this paper against the
fourth.

\paragraph{Stream 1: policy-gradient variance and temporal estimation}
\citet{williams1992reinforce} and \citet{sutton2000policygradient} establish the
score-function structure that Proposition~\ref{prop:1} operates on;
\citet{greensmith2004variance} analyse variance of gradient estimates;
\citet{schulman2016gae} formalise the bias--variance trade-off of temporally
localized advantage estimation; \citet{kearns2000bias} bound the error of TD($k$)
and TD($\lambda$) updates and show that the best $k$ or $\lambda$ depends on how
accurate the current value estimate is; and \citet{tucker2018mirage} show that
learned action-dependent baselines can fail to deliver their expected variance
reduction over state-dependent ones.
\citet{ilyas2020closer} measure how far deep policy-gradient estimates and learned
value baselines sit from their true counterparts. Adapting $\lambda$ during learning
is itself established: \citet{white2016greedy} adapt the trace parameter
online, and \citet{xu2018metagradient} meta-learn $\lambda$ in actor--critic
control; our resolution sweep (Section~\ref{sec:resolution}) differs in measuring
how the best $\lambda$ moves with a controlled transition-value fidelity in policy
learning, not in treating $\lambda$ as adjustable or in predicting that a worse
value estimate favours a larger $\lambda$, which \citet{kearns2000bias} already
imply for value estimation.
This stream supplies the mechanism by which localization can hurt.

\paragraph{Stream 2: reward redistribution and process supervision}
\citet{ng1999policy} give the invariance we rely on to scope \emph{harmful} to
dynamics rather than optima. \citet{rudder} decompose delayed return into per-step
contributions; \citet{uesato2022process} and \citet{lightman2023verify} move
supervision from terminal outcomes to intermediate steps. This stream motivates
finer credit but does not ask how accurate it must be.

\paragraph{Stream 3: fine-grained credit for language agents}
\citet{vineppo} replace a learned critic with Monte-Carlo branch values;
\citet{gigpo} combine trajectory- and step-level advantages without a critic;
\citet{hcapo} use the model as a post-hoc critic; \citet{graphgpo} and
\citet{sapo} attribute credit over graphs; \citet{rredcot} redistribute across
segments; \citet{trace} derive turn-level rewards from changes in estimated state
value; \citet{abseeker} backtrack from ground-truth answers; \citet{igpo} use
information gain; \citet{cso} select verified critical steps; \citet{ssvpo} apply
Shapley values. Surveys catalogue the breadth~\citep{creditsurvey}. These methods
ask \emph{how} to assign finer credit.

\paragraph{Stream 4: reliability and adaptive granularity}
The closest neighbours ask \emph{where} and \emph{whether}. \citet{vpr} show that
dense verifier-grounded rewards help only when the verifier is reliable, and, in
their first version, that a sufficiently weak oracle is actively harmful relative
to an untrained model (later versions replace that experiment);
\citet{ecpo} calibrate step-level credit and gate it by variance;
\citet{gaca} adapt credit granularity to state criticality.

\paragraph{Our position: the fidelity limit}
Stream~3 asks how to assign finer credit; stream~4 asks where. We ask when the
evidence is good enough to justify finer credit at all, and answer on a measured
axis. The distinction from each neighbour is specific. \citet{vpr} (v1) exhibit harm
from an unreliable \emph{verifier} across three oracle strengths without a fidelity
metric or threshold; we degrade \emph{transition-value fidelity} continuously,
identify a comparator-dependent crossover band around
$\rho_{\Delta V}=0.2$--$0.4$ under unstructured error, and show that the harmful
regime survives a same-objective, unbiased coarse-credit comparison (per training
iteration; at a common interaction budget it shrinks to $-0.04$ to $-0.09$ AUC)
rather than resting on a comparison to an untrained model.
\citet{gaca} make granularity a function of state criticality; we argue a prior
constraint binds, since a critical state does not justify localized credit if the
estimator cannot resolve $V(s_{t+1})-V(s_t)$ there. \citet{ecpo} calibrate credit
that is already assumed worth assigning; we ask whether it is.

\paragraph{The sharper gap: the field has no axis for error \emph{shape}}
Stream~4 and this paper share the assumption that an estimator's reliability can
be summarised by how accurate it is. Section~\ref{sec:structure} shows it cannot.
Two estimators at an identical $\rho_{\Delta V}$ differ by $0.29$ AUC and by
whether they help at all, according to whether their error is shared across states
they treat alike --- a quantity that, to our knowledge, no work in any of the four
streams reports, for learned critics or for process reward models. Work on reward
hacking of process reward models is the nearest relative (the survey of
\citet{creditsurvey} covers one such method, PURE, which targets it): it
asks whether a verifier can be exploited, which is also a question about the
structure of its mistakes rather than their rate, but it asks it of the policy's
incentive to exploit rather than of the gradient the mistakes produce. The reason
the axis is unoccupied appears structural rather than accidental. It is only
visible in a design that holds the trajectory total fixed --- otherwise a change
in error shape is confounded with a change in the objective --- and methods whose
contribution is the information they add have no reason to build one.

Finally, the empirical observation that $\rho(V)=0.52$ coexists with
$\rho_{\Delta V}=0.106$ suggests the field may be measuring the wrong quantity when
judging a critic's suitability for credit assignment. \citet{vineppo} report the
same split from the ranking side; we quantify it against a disjoint reference and
place it on the fidelity axis.

\paragraph{Cost accounting} Overhead is reported across this literature ---
\citet{rredcot} at $1.5\text{--}2\times$, \citet{hcapo} at 8.3\% of training time,
\citet{vineppo} in wall-clock, and \citet{ssvpo} fixes a total computation budget
across all compared algorithms. We do not claim cost-awareness is absent. What is
absent is a \emph{sweep}: cost is reported or held fixed, never varied to locate
the point at which buying accuracy stops paying.

\paragraph{Broader context} Complementary lines address the bottleneck from the side
of exploration and training stability rather than credit: reference-guided
fine-tuning for problems on which no correct trajectory is sampled~\citep{regft},
and prolonged training with entropy and stability controls~\citep{prolongedrl}. All
of this sits within the wider shift to critic-free, outcome-level policy
optimisation~\citep{grpo,dapo,rloo}. \citet{echochamber}
report that post-training can narrow output diversity even as single-sample
accuracy improves --- a caveat that applies to our own learning-curve metric,
which is single-sample.

%% file: appendix_setup.tex
\paragraph{Controlled MDPs} Eight worlds are used for the fidelity frontier: five
generated from a parametrised grid (\texttt{g\_r\{1,2\}\_i\{3,4\}\_s\{1,2,3\}\_c2},
varying required-item count, item count, shelves and cart capacity) and three
hand-specified instances (\texttt{depot\_base}, \texttt{depot\_tight},
\texttt{depot\_manyview}). All are deterministic finite MDPs with 128--420 states
and 23--50 exact bisimulation classes.

\begin{center}\small
\begin{tabular}{l p{0.56\textwidth}}\toprule
quantity & value \\\midrule
policy parameterisation & tabular softmax over exact bisimulation classes \\
GRPO group size $G$ & 8 \\
episodes per iteration & 64 \\
iterations per run & 100 (AUC over the first 40) \\
step budget \texttt{max\_steps} & per world, $H\in\{12,16,24,32\}$ (24 for the three \texttt{depot} worlds) \\
reward & $+1$ for shipping the correct cart, $-1$ for shipping an incorrect one, $0$ otherwise; no step cost \\
learning-rate grid & $\{5.6, 22.4, 89.6, 358.4, 716.8, 1433.6, 2867.2, 5734.4\}$ (steps of $\times4$, then $\times2$; the $V(s_0)$ control adds $11{,}468.8$) \\
LR selection & per (world, rung, arm), 20 seeds, disjoint from evaluation \\
evaluation seeds & 100 paired for the noisy injected-noise rungs of the frontier and
comparator ladders (Sec.~\ref{sec:frontier} and Figure~\ref{fig:frontier}; 60 for its exact-$V$ and Monte-Carlo rungs and
Figure~\ref{fig:curves}); 100 paired for persistence, structure, alignment and
resolution (Secs.~\ref{sec:structure}, \ref{sec:resolution}). Offset
$10{,}000$ from selection seeds in every experiment, including the
stochastic-regime ladder of Sections~\ref{sec:horizon}--\ref{sec:cost} (Appendix~\ref{app:methods}) \\
\bottomrule\end{tabular}\end{center}

\paragraph{AUC definition} In the controlled MDPs of
Sections~\ref{sec:theory}--\ref{sec:frontier} (frontier, persistence, structure
and resolution), learning-curve area is the mean episodic return over the first
40 training iterations. With the reward above, return is $P(\text{correct
ship})-P(\text{incorrect ship})$ rather than a success rate, so it can be
negative, and the window is fixed in iterations rather than in environment
interactions: episode lengths depend on the policy, and the Monte-Carlo rungs'
branch rollouts are not charged in this window. Runs continue to 100 iterations;
the full-window area is recorded but not used as the primary endpoint, because all
arms saturate. In the stochastic-regime experiments of
Sections~\ref{sec:horizon}--\ref{sec:cost}, learning-curve area is instead the
mean success rate interpolated onto a common budget of total environment
interactions, so arms spending extra interactions on value estimation are charged
for them.

\paragraph{Robustness: a common interaction budget} Because the controlled-MDP
endpoint counts iterations, an arm whose episodes run longer consumes more
interactions per iteration. We therefore replayed every run of the frontier and
comparator ladders with an interaction counter (identical code and seeds, 60
paired seeds per cell; the replay reproduces all $30{,}720$ stored areas exactly)
and re-scored each at a common budget of total environment interactions per world
--- the critic-free arm's median after 40 iterations, with branch rollouts
charged. This leaves the harm
against critic-free training at $\rho_{\Delta V}=0.05$ in $8$ of $8$ worlds at
every budget and endpoint and the broadcast crossing at $0.40$, puts the
critic-free crossing at $0.20$--$0.30$ (against $0.30$ per iteration on these
seeds), and deepens the harm at $0.2$ ($-0.186$ against $-0.099$, significant in
$7$ of $8$ against $5$). It does \emph{not} preserve the harm against the
same-objective coarse arm at $\rho_{\Delta V}=0.05$: there it is significant in
$3$ of $8$ worlds on return ($1$--$5$ across budgets of 20, 40 and 60
iterations, with up to $3$ significantly in the other direction) and in $6$ of
$8$ on success rate but by only $0.03$--$0.10$ on average across budgets ($0.06$ at
40 iterations); the harm against coarse at
$\rho_{\Delta V}=0.2$ is of similar size ($-0.08$ to $-0.09$) and significant in
$4$--$7$ of $8$ worlds across budgets. Once branch rollouts are charged, a single
iteration of the Monte-Carlo rungs exceeds the budget, so their per-iteration
areas are fidelity operating points, not cost-matched results. Scoring success
rate instead of return changes no per-iteration count by more than one world.

\paragraph{Noise calibration} Degraded values are $\hat V = V + \varepsilon$ with
$\varepsilon$ drawn once per $(t,s)$ cell per iteration and held fixed within it,
so a state visited twice receives the same error, as a critic's would. The scale
solves $\sigma = \mathrm{sd}(\delta)\sqrt{1/\rho^2-1}/\sqrt2$ for a target
\emph{Pearson} $\rho$ on $\delta$, recomputed each iteration from the realised
$\mathrm{sd}(\delta)$ so that fidelity does not drift as the policy improves.
Realised correlations are recorded for the structure and resolution sweeps,
where they lie within $0.08$ of their targets
(Tables~\ref{tab:structure} and~\ref{tab:resolution}; not for the $\lambda=1$
column of the latter, which reuses coarse-arm runs); the frontier and
persistence runs did not record them (fidelity tracking was enabled only for
seeds below $4$, and evaluation seeds start at $10{,}000$).
\textbf{Terminal and truncation cells.} $V$ is zero by construction on terminal
states and on the truncation row, and the error is kept off those cells.
Perturbing them would add an error term to the last TD residual of each episode,
so localized credit would no longer be exactly total-matched with the broadcast
arm and GAE at $\lambda=1$ would no longer equal the coarse arm. As a robustness
check we compared every arm that reads those cells (the localized arm of the
frontier, comparator and persistence ladders, the structured and alignment arms,
the resolution sweep, the $V(s_0)$ control and its $2\times2$ companion, the
localized rows of the gradient diagnostic, and the stochastic-regime ladder)
with runs that also perturb them: in the tabular experiments per-world crossings
differ by at most one rung and per-world significance counts by at most three
worlds, the frozen-coarse rows of the gradient diagnostic by at most $0.003$ in
$\widehat{\|b\|^2}$, and no headline result changes sign. In the stochastic-regime
ladder that comparison also changes the evaluation seeds, and two of its twelve
per-cell crossings differ by more than one rung. The coarse, broadcast and
critic-free arms of the tabular experiments never read those cells.

\paragraph{Arms} \emph{Critic-free outcome-level training} is standard GRPO: one
group-normalised return per trajectory, broadcast to every step. The
\emph{total-matched broadcast control} assigns $(R-V(s_0))/T_i$ to each step so
that the signed per-episode total equals that of localized credit; it is a
diagnostic control for placement, \textbf{not} a stand-in for conventional
trajectory-level training: it reweights episodes by inverse length, and
Table~\ref{tab:graddiag} shows its large squared bias is almost entirely a scalar
shrinkage of the gradient ($\mathbb{E}[\hat g]\approx0.07\,g^\star$), which a per-arm
learning rate absorbs, with under $1\%$ of $\|g^\star\|$ orthogonal to $g^\star$. \emph{Localized credit} uses
$\delta_t = r_t + \hat V(s_{t+1}) - \hat V(s_t)$.

\paragraph{Same-objective coarse credit} $A_t = R - \hat V(s_t)$, using the same
degraded $\hat V$ as the localized arm at each fidelity rung, the same optimizer,
learning-rate grid, seeds and rollout budget. It credits the whole episode return
at every step and \textbf{does not divide by trajectory length}. Because
$\hat V(s_t)$ enters only as a state-dependent baseline, the estimator targets the
original expected-return policy gradient for any $\hat V$, however poor ---
confirmed empirically in Table~\ref{tab:graddiag}, where its split-sample squared
bias is never detectably positive at any fidelity tested: every i.i.d.\ 95\%
interval contains zero, and under frozen error the range over draws contains zero
at $\rho_{\Delta V}=0.05$ and lies slightly \emph{below} it at $0.4$
(Appendix~\ref{app:methods}). It is therefore the
comparator that isolates \emph{temporal placement} while holding estimator and
objective fixed, and the one against which the harmful regime is reported most
conservatively (negative in 8/8 worlds, significant in 6/8 at $\rho_{\Delta V}=0.05$, 100 paired seeds, per training iteration; see the common-budget check above).

\paragraph{Stochastic-regime fidelity ladder} Table~\ref{tab:stochladder} gives the
injected-noise ladder of the stochastic worlds of
Sections~\ref{sec:horizon}--\ref{sec:cost}, scored like the exact-$V$ comparison
there, on evaluation seeds disjoint from its learning-rate selection seeds.

\input{tab_stochladder}

%% file: tab_stochladder.tex
\begin{table}[t]\centering\small
\caption{Stochastic-regime fidelity ladder: $\Delta$AUC of localized credit with $\rho_{\Delta V}$-calibrated value error against critic-free training, success rate at matched total interactions, 20 paired seeds per cell, learning rate selected per arm. $^{+}$/$^{-}$: paired 95\% interval excludes zero. Crossing: first rung, descending, at which the advantage is not significantly positive; $<0.2$: below the ladder, the case in half the cells, so the median crossing is bounded above rather than located. Evaluation seeds are disjoint from the learning-rate selection seeds (offset $10{,}000$). Effects are small because critic-free training already reaches high success in most cells (column ``base'').}\label{tab:stochladder}
\begin{tabular}{rrr rrrrr r r}\toprule
$H$ & $d$ & base & $0.8$ & $0.6$ & $0.4$ & $0.3$ & $0.2$ & exact $V$ & crossing \\\midrule
8 & 0.125 & 0.97 & $+0.015$ & $+0.014$ & $+0.014$ & $+0.014$ & $-0.024$ & $+0.014$ & 0.8 \\
8 & 0.25 & 0.94 & $+0.013^{+}$ & $+0.012^{+}$ & $+0.017^{+}$ & $-0.035$ & $-0.021^{-}$ & $+0.013^{+}$ & 0.3 \\
8 & 0.5 & 0.95 & $+0.038^{+}$ & $+0.031^{+}$ & $+0.032^{+}$ & $+0.013$ & $+0.011^{+}$ & $+0.037^{+}$ & 0.3 \\
16 & 0.125 & 0.91 & $+0.009^{+}$ & $+0.009^{+}$ & $+0.007^{+}$ & $-0.004$ & $-0.009$ & $+0.009^{+}$ & 0.3 \\
16 & 0.25 & 0.95 & $+0.019^{+}$ & $+0.018^{+}$ & $+0.017^{+}$ & $+0.000$ & $-0.004$ & $+0.023^{+}$ & 0.3 \\
16 & 0.5 & 0.93 & $+0.062^{+}$ & $+0.057^{+}$ & $+0.036^{+}$ & $+0.035^{+}$ & $+0.029^{+}$ & $+0.060^{+}$ & $<0.2$ \\
32 & 0.125 & 0.82 & $+0.052^{+}$ & $+0.052^{+}$ & $+0.050^{+}$ & $+0.025$ & $+0.022$ & $+0.052^{+}$ & 0.3 \\
32 & 0.25 & 0.91 & $+0.072^{+}$ & $+0.068^{+}$ & $+0.056^{+}$ & $+0.066^{+}$ & $+0.042^{+}$ & $+0.072^{+}$ & $<0.2$ \\
32 & 0.5 & 0.92 & $+0.070^{+}$ & $+0.070^{+}$ & $+0.069^{+}$ & $+0.066^{+}$ & $+0.039^{+}$ & $+0.076^{+}$ & $<0.2$ \\
64 & 0.125 & 0.77 & $+0.131^{+}$ & $+0.130^{+}$ & $+0.129^{+}$ & $+0.126^{+}$ & $+0.072^{+}$ & $+0.131^{+}$ & $<0.2$ \\
64 & 0.25 & 0.88 & $+0.114^{+}$ & $+0.114^{+}$ & $+0.106^{+}$ & $+0.104^{+}$ & $+0.090^{+}$ & $+0.108^{+}$ & $<0.2$ \\
64 & 0.5 & 0.90 & $+0.093^{+}$ & $+0.093^{+}$ & $+0.092^{+}$ & $+0.089^{+}$ & $+0.064^{+}$ & $+0.094^{+}$ & $<0.2$ \\
\midrule
\multicolumn{3}{l}{cells better / worse} & 11/0 & 11/0 & 11/0 & 6/0 & 7/1 & 11/0 & median $\le0.3$ \\
\bottomrule\end{tabular}\end{table}

%% file: appendix_methods.tex
\paragraph{Grouped-sampler seed collapse} Passing a single seed with
\texttt{num\_samples}$=K$ did not produce $K$ independent samples on our backend:
1--2 distinct completions of 8. Measured effect on group composition at $G=8$:
12.0\% of groups mixed under the faulty path versus 60.0\% under independent
sampling. All measurements reported here use independent sampling.

\paragraph{Estimate/reference sample overlap} Computing fidelity with an estimate
that shares samples with its reference inflates $\rho$: +0.171 in our data
(Spearman $0.561 \to 0.732$ at K=32; the Pearson figures this paper reports elsewhere are $0.794$ raw). All fidelity numbers here use a disjoint reference.

\paragraph{Low-seed learning-rate selection} Selecting the learning rate per arm
from few seeds overfits seed noise. Increasing selection from 6 to 20 seeds moved
grid-edge optima from 27/192 to 4/192 cells. Magnitude and direction depend on the
arms' LR-response surfaces and are not predictable in advance.

\paragraph{Fidelity metric, and why it is Pearson} The synthetic ladder is
calibrated by adding state-fixed Gaussian error and solving
$\sigma = \mathrm{sd}(\delta)\sqrt{1/\rho^2-1}/\sqrt 2$ for a target
\emph{Pearson} correlation on $\delta$. Spearman correlations on the same data are
substantially lower (rung $0.8 \to 0.324$; $0.4 \to 0.156$; $0.2 \to 0.083$), so
the two cannot be used interchangeably. For comparability with prior work that
reports rank correlations, the Spearman values of the operating points are:
learned critic $0.055$; MC $K=4,8,16,32$: $0.360$, $0.400$, $0.433$, $0.561$;
reference split-half $0.382$ (Spearman--Brown $0.552$, ceiling $0.743$).

\paragraph{Selection and evaluation seeds are disjoint} Learning rates are chosen
per arm on one seed block and every reported comparison is run on a disjoint block
(offset $10{,}000$). This holds for the frontier, persistence, structure and
resolution results, the $V(s_0)$ control of Section~\ref{sec:theory} (evaluation
seeds offset $10{,}000$ from its selection seeds $0$--$19$), and the
stochastic-regime runs of Sections~\ref{sec:horizon}--\ref{sec:cost} (selection on
seeds from $0$, evaluation on seeds $10{,}000$--$10{,}019$, learning rate chosen on
final success).

\paragraph{Statistical protocol} Comparisons are paired by seed: an arm and its
comparator share the rollout RNG stream at a given seed. Per-world intervals are
95\% confidence intervals on the paired difference of learning-curve areas, using
the normal approximation with the paired standard error; bootstrap intervals
are used for correlation statistics, where normality is less safe: for the
headline critic and Monte-Carlo fidelity statistics a problem-level cluster bootstrap
(4{,}000 resamples, resampling problems with all their pairs), elsewhere a pair-level
bootstrap (2{,}000 resamples). Three exceptions: intervals on effects pooled over worlds (the persistence
control $-0.141$ $[-0.173,-0.106]$, the $\lambda$-sweep deficits and contrasts, the
$V(s_0)$ control)
are percentile bootstraps over the eight per-world means; crossing intervals are
bootstraps of a median of eight values, which is coarse at that sample size; and
the stochastic-regime intervals of Sections~\ref{sec:horizon}--\ref{sec:cost} use
an unpaired standard error although the arms share seeds. The eight worlds are
not a random sample of environments (five come from one parametric generator,
three are \texttt{depot} variants), so world-level intervals describe these
worlds. Claims of the form ``significant in $k/n$ worlds'' count cells whose paired
interval excludes zero, and are reported per cell rather than pooled; we do not
apply a multiplicity correction and the per-cell intervals should be read
accordingly.

\paragraph{Why disjoint seeds matter here} Selecting learning rates on the
evaluation seeds has a measurable effect, in the direction that flatters the
treatment. With shared seeds the median crossing of the total-matched-broadcast
contrast is $0.30$ rather than $0.40$: three of eight worlds appear to cross at
$\rho_{\Delta V}=0.2$ that in fact cross at $0.4$. The harm result is unaffected ---
localized credit is significantly worse than its comparator in 8 of 8 worlds at
$\rho_{\Delta V}=0.05$ under both seed regimes --- and the effect is not the same
for every comparator: on the same runs the critic-free crossing moves the other
way, from $0.40$ with shared seeds to $0.20$ with disjoint ones (both comparisons
on runs that also perturb terminal cells, Appendix~\ref{app:setup}; the reported
critic-free crossing is $0.30$).

\paragraph{Input validation} The pipeline raises on unrecognised rung labels and
arm names and asserts that every text substitution matched; none of the reported
numbers depends on a silently substituted input.

\paragraph{Intervals on the split-sample squared bias} Resampling the $3{,}000$
batches with replacement and then splitting the resample into halves would let a
duplicated batch land in both halves and add a positive $\|d_i\|^2$ term, giving
intervals above zero and above their own point estimates (for example
$[+0.042,+0.098]$ around $+0.0032$). The point estimates average random
permutation splits and are unaffected. The intervals below resample batches but
exclude pairs formed from copies of the same batch (all-pairs estimate, 4{,}000 resamples; an analytic variance agrees to
within about $10\%$, and replicate batch sets show the intervals are
conservative). Every i.i.d.\ localized and coarse interval contains zero. Frozen rows are unaffected: their spread
is taken over draws.

\begin{center}\small
\begin{tabular}{lrr rr}\toprule
& \multicolumn{2}{c}{\texttt{depot\_base}} & \multicolumn{2}{c}{\texttt{depot\_tight}} \\
\cmidrule(lr){2-3}\cmidrule(lr){4-5}
i.i.d.\ row & $\widehat{\|b\|^2}$ & 95\% CI & $\widehat{\|b\|^2}$ & 95\% CI \\\midrule
\quad exact $V$ & +0.0000 & [-0.0001, +0.0002] & -0.0000 & [-0.0001, +0.0000] \\
\quad $\rho_{\Delta V}=0.8$ & +0.0000 & [-0.0001, +0.0002] & -0.0000 & [-0.0001, +0.0000] \\
\quad $\rho_{\Delta V}=0.6$ & +0.0000 & [-0.0001, +0.0002] & -0.0000 & [-0.0001, +0.0001] \\
\quad $\rho_{\Delta V}=0.4$ & +0.0001 & [-0.0003, +0.0005] & -0.0001 & [-0.0002, +0.0002] \\
\quad $\rho_{\Delta V}=0.3$ & +0.0001 & [-0.0005, +0.0008] & -0.0001 & [-0.0004, +0.0003] \\
\quad $\rho_{\Delta V}=0.2$ & +0.0003 & [-0.0011, +0.0018] & -0.0003 & [-0.0009, +0.0008] \\
\quad $\rho_{\Delta V}=0.1$ & +0.0010 & [-0.0044, +0.0072] & -0.0009 & [-0.0038, +0.0031] \\
\quad $\rho_{\Delta V}=0.05$ & +0.0027 & [-0.0179, +0.0288] & -0.0031 & [-0.0152, +0.0126] \\
\quad coarse, exact $V$ & -0.0004 & [-0.0010, +0.0004] & -0.0001 & [-0.0004, +0.0002] \\
\quad coarse, $\rho_{\Delta V}=0.4$ & -0.0003 & [-0.0010, +0.0005] & -0.0001 & [-0.0005, +0.0003] \\
\quad coarse, $\rho_{\Delta V}=0.05$ & +0.0026 & [-0.0054, +0.0129] & -0.0013 & [-0.0059, +0.0036] \\
broadcast, exact $V$ & +0.867 & [+0.865, +0.869] & +0.859 & [+0.858, +0.861] \\
\bottomrule\end{tabular}\end{center}

\paragraph{Ladder range} The structure ladder of Section~\ref{sec:structure} runs to
$\rho_{\Delta V}=0.95$ so that the $\kappa=0.9$ crossing does not sit at the top rung,
where a crossing cannot be told from one the grid is too short to see; the
$\kappa=0.9$ arm is significantly positive in $8$ of $8$ worlds at $0.9$ and $0.95$.

\paragraph{Pairing} Every contrast subtracts per seed, and the analysis scripts
assert that the two seed sets are identical before differencing, including where the
comparator comes from a different data file (the resolution sweep of
Section~\ref{sec:resolution}).

\paragraph{Two crossing conventions, and why both are reported} A fidelity
crossing can be read off a ladder in two ways, and they are not interchangeable.
The \emph{grid convention} used throughout this paper takes, per world, the first
rung at which the advantage stops being significantly positive scanning from high
fidelity down, and reports the median over worlds. It is conservative and it is
what the significance test actually licenses, but its value is always a grid node,
so per-world crossings take only three or four distinct values on a seven-rung
ladder and the median can jump a whole rung when a minority of worlds move one
step. The \emph{interpolated convention} locates each world's crossing by linear
interpolation of its $\Delta$AUC$(\rho_{\Delta V})$ curve through zero, taking the
highest-fidelity bracket when a curve crosses more than once, and puts a cluster
bootstrap over worlds around the median. It has a resolution finer than the grid
and an interval, but it ignores the significance of each point and assumes the
curve is locally linear between rungs.

The two disagree in instructive ways, which is why shifts are reported paired by
world under the interpolated convention and the grid value is given alongside.
Under persistence the grid convention moves the critic-free crossing $0.30 \to
0.40$ where the interpolated shift is $+0.068$ $[+0.025,+0.123]$; two worlds
moving up carried the median across a node. On the same data the grid reports the
broadcast crossing as unmoved, $0.40$ in both regimes, where interpolation makes
it the \emph{larger} shift of the two, $+0.121$ $[+0.061,+0.222]$ in $8$ of $8$
worlds. For the structure ladder the grid understates the move ($0.40 \to 0.70$,
with four worlds at $0.6$ and four at $0.8$, against interpolated
$0.387 \to 0.772$), so the claim that error structure doubles the required
fidelity rests on the interpolated estimate; on the grid it is a rise by three
quarters. The same procedure is applied to all three ladders.

%% file: main.bbl
\begin{thebibliography}{37}
\providecommand{\natexlab}[1]{#1}
\providecommand{\url}[1]{\texttt{#1}}
\expandafter\ifx\csname urlstyle\endcsname\relax
  \providecommand{\doi}[1]{doi: #1}\else
  \providecommand{\doi}{doi: \begingroup \urlstyle{rm}\Url}\fi

\bibitem[Ahmadian et~al.(2024)Ahmadian, Cremer, Gall{\'e}, Fadaee,
  et~al.]{rloo}
Arash Ahmadian, Chris Cremer, Matthias Gall{\'e}, Marzieh Fadaee, et~al.
\newblock Back to basics: Revisiting {REINFORCE}-style optimization for
  learning from human feedback in {LLMs}.
\newblock In \emph{ACL}, 2024.
\newblock arXiv:2402.14740.

\bibitem[Arjona-Medina et~al.(2019)Arjona-Medina, Gillhofer, Widrich,
  Unterthiner, Brandstetter, and Hochreiter]{rudder}
Jose~A. Arjona-Medina, Michael Gillhofer, Michael Widrich, Thomas Unterthiner,
  Johannes Brandstetter, and Sepp Hochreiter.
\newblock {RUDDER}: Return decomposition for delayed rewards.
\newblock In \emph{NeurIPS}, 2019.

\bibitem[Cheng et~al.(2026)Cheng, He, Feng, Xu, Yan, Feng, and An]{graphgpo}
Xin Cheng, Shuo He, Lang Feng, HaiYang Xu, Ming Yan, Lei Feng, and Bo~An.
\newblock Beyond trajectory-level attribution: Graph-based credit assignment
  for agentic {RL}.
\newblock \emph{arXiv:2605.26684}, 2026.

\bibitem[Clay et~al.(2026)Clay, Gollapudi, Harilal, Jang, Morrison, Oh, and
  Jaques]{demystifying}
Donovan Clay, Saket Gollapudi, Sankar Harilal, Min Jang, Jacob Morrison,
  Sewoong Oh, and Natasha Jaques.
\newblock Demystifying reinforcement learning post-training of language models.
\newblock \emph{arXiv:2608.24949}, 2026.

\bibitem[Feng et~al.(2025)Feng, Xue, Liu, and An]{gigpo}
Lang Feng, Zhenghai Xue, Tingcong Liu, and Bo~An.
\newblock Group-in-group policy optimization for {LLM} agent training.
\newblock In \emph{NeurIPS}, 2025.
\newblock arXiv:2505.10978.

\bibitem[Greensmith et~al.(2004)Greensmith, Bartlett, and
  Baxter]{greensmith2004variance}
Evan Greensmith, Peter~L. Bartlett, and Jonathan Baxter.
\newblock Variance reduction techniques for gradient estimates in reinforcement
  learning.
\newblock \emph{JMLR}, 5:\penalty0 1471--1530, 2004.

\bibitem[Hendrycks et~al.(2021)Hendrycks, Burns, Kadavath, Arora,
  et~al.]{hendrycks2021math}
Dan Hendrycks, Collin Burns, Saurav Kadavath, Akul Arora, et~al.
\newblock Measuring mathematical problem solving with the {MATH} dataset.
\newblock In \emph{NeurIPS Datasets and Benchmarks}, 2021.

\bibitem[Ielanskyi et~al.(2026)Ielanskyi, Schweighofer, Aichberger, and
  Hochreiter]{rredcot}
Mykyta Ielanskyi, Kajetan Schweighofer, Lukas Aichberger, and Sepp Hochreiter.
\newblock {RREDCoT}: Segment-level reward redistribution for reasoning models.
\newblock \emph{arXiv:2606.06475}, 2026.

\bibitem[Ilyas et~al.(2020)Ilyas, Engstrom, Santurkar, Tsipras, Janoos,
  Rudolph, and Madry]{ilyas2020closer}
Andrew Ilyas, Logan Engstrom, Shibani Santurkar, Dimitris Tsipras, Firdaus
  Janoos, Larry Rudolph, and Aleksander Madry.
\newblock A closer look at deep policy gradients.
\newblock In \emph{ICLR}, 2020.
\newblock arXiv:1811.02553.

\bibitem[Kazemnejad et~al.(2025)Kazemnejad, Aghajohari, Portelance, Sordoni,
  Reddy, Courville, and Roux]{vineppo}
Amirhossein Kazemnejad, Milad Aghajohari, Eva Portelance, Alessandro Sordoni,
  Siva Reddy, Aaron Courville, and Nicolas~Le Roux.
\newblock {VinePPO}: Refining credit assignment in {RL} training of {LLMs}.
\newblock In \emph{ICML}, 2025.
\newblock arXiv:2410.01679.

\bibitem[Kearns and Singh(2000)]{kearns2000bias}
Michael Kearns and Satinder Singh.
\newblock Bias-variance error bounds for temporal difference updates.
\newblock In \emph{Proceedings of the Thirteenth Annual Conference on
  Computational Learning Theory ({COLT})}, pages 142--147, 2000.

\bibitem[Li et~al.(2026{\natexlab{a}})Li, Zeng, Fang, Liang, Song, Liu, Mi, and
  Yu]{cso}
Mukai Li, Qingcheng Zeng, Tianqing Fang, Zhenwen Liang, Linfeng Song, Qi~Liu,
  Haitao Mi, and Dong Yu.
\newblock Verified critical step optimization for {LLM} agents.
\newblock In \emph{Findings of the Association for Computational Linguistics:
  ACL 2026}, 2026{\natexlab{a}}.
\newblock arXiv:2602.03412.

\bibitem[Li et~al.(2026{\natexlab{b}})Li, Zhou, Duan, and Chen]{ecpo}
Yuanfan Li, Qi~Zhou, Wenjing Duan, and Lu~Chen.
\newblock When denser credit is not enough: Evidence-calibrated policy
  optimization for long-horizon {LLM} agent training.
\newblock \emph{arXiv:2606.05885}, 2026{\natexlab{b}}.

\bibitem[Li et~al.(2026{\natexlab{c}})Li, Cao, Qiao, and Hu]{ssvpo}
Yugu Li, Zehong Cao, Jianglin Qiao, and Siyi Hu.
\newblock {SSVPO}: Effective step-level credit assignment for {RL} training of
  language models.
\newblock In \emph{ICLR}, 2026{\natexlab{c}}.

\bibitem[Liang et~al.(2026)Liang, Liu, Luo, Yang, Zhang, Min, Huang, Zhang, Qi,
  Xu, Ran, Pan, and Chong]{gaca}
Taoran Liang, Yang Liu, Shang Luo, Yingguang Yang, Rongrong Zhang, Yingzong
  Min, Yulin Huang, Jianshen Zhang, Yongzhi Qi, Kefu Xu, Congjing Ran, Bin Pan,
  and Bin Chong.
\newblock Granularity-adaptive credit assignment for long-horizon {LLM} agent
  reinforcement learning.
\newblock \emph{arXiv:2609.12424}, 2026.

\bibitem[Lightman et~al.(2023)Lightman, Kosaraju, Burda, Edwards,
  et~al.]{lightman2023verify}
Hunter Lightman, Vineet Kosaraju, Yura Burda, Harri Edwards, et~al.
\newblock Let's verify step by step.
\newblock \emph{arXiv:2305.20050}, 2023.

\bibitem[Liu et~al.(2025)Liu, Diao, Hu, Lu, Dong, Zhang, Bukharin, Zhang, Zeng,
  Sreedhar, Shen, Mosallanezhad, Zhang, Yang, Yang, Kuchaiev, Liu, Yu,
  Molchanov, Choi, Kautz, and Dong]{prolongedrl}
Mingjie Liu, Shizhe Diao, Jian Hu, Ximing Lu, Xin Dong, Hao Zhang, Alexander
  Bukharin, Shaokun Zhang, Jiaqi Zeng, Makesh~Narsimhan Sreedhar, Gerald Shen,
  David Mosallanezhad, Di~Zhang, Jonas Yang, June Yang, Oleksii Kuchaiev,
  Guilin Liu, Zhiding Yu, Pavlo Molchanov, Yejin Choi, Jan Kautz, and Yi~Dong.
\newblock Scaling up {RL}: Unlocking diverse reasoning in {LLMs} via prolonged
  training.
\newblock \emph{arXiv:2507.12507}, 2025.

\bibitem[Liu et~al.(2026)Liu, Feng, Qin, Chen, Yu, Gao, Yang, and Xu]{sapo}
Yuchen Liu, Yingjie Feng, Lixiong Qin, Jiasi Chen, Jianing Yu, Sheng Gao, Sheng
  Yang, and Weiran Xu.
\newblock Beyond trajectory rewards: Step-level credit assignment for agentic
  search via graph modeling.
\newblock \emph{arXiv:2605.29697}, 2026.

\bibitem[Lu et~al.(2026)Lu, Ye, Wang, Du, Jin, Liu, and Chen]{abseeker}
Yijun Lu, Rui Ye, Jiajun Wang, Yuwen Du, Tian Jin, Songhua Liu, and Siheng
  Chen.
\newblock {ABSeeker}: Training long-horizon search agents via
  answer-backtracked credit assignment.
\newblock \emph{arXiv:2608.05102}, 2026.

\bibitem[Ng et~al.(1999)Ng, Harada, and Russell]{ng1999policy}
Andrew~Y. Ng, Daishi Harada, and Stuart Russell.
\newblock Policy invariance under reward transformations: Theory and
  application to reward shaping.
\newblock In \emph{ICML}, 1999.

\bibitem[Schulman et~al.(2016)Schulman, Moritz, Levine, Jordan, and
  Abbeel]{schulman2016gae}
John Schulman, Philipp Moritz, Sergey Levine, Michael Jordan, and Pieter
  Abbeel.
\newblock High-dimensional continuous control using generalized advantage
  estimation.
\newblock In \emph{ICLR}, 2016.
\newblock arXiv:1506.02438.

\bibitem[Schulman et~al.(2017)Schulman, Wolski, Dhariwal, Radford, and
  Klimov]{schulman2017ppo}
John Schulman, Filip Wolski, Prafulla Dhariwal, Alec Radford, and Oleg Klimov.
\newblock Proximal policy optimization algorithms.
\newblock \emph{arXiv:1707.06347}, 2017.

\bibitem[Shao et~al.(2024)Shao, Wang, Zhu, Xu, Song, et~al.]{grpo}
Zhihong Shao, Peiyi Wang, Qihao Zhu, Runxin Xu, Junxiao Song, et~al.
\newblock {DeepSeekMath}: Pushing the limits of mathematical reasoning in open
  language models.
\newblock \emph{arXiv:2402.03300}, 2024.

\bibitem[Sutton et~al.(2000)Sutton, McAllester, Singh, and
  Mansour]{sutton2000policygradient}
Richard~S. Sutton, David McAllester, Satinder Singh, and Yishay Mansour.
\newblock Policy gradient methods for reinforcement learning with function
  approximation.
\newblock In \emph{NeurIPS}, 2000.

\bibitem[Tan et~al.(2026)Tan, Yang, Chen, Shao, Wen, Shen, Luo, Du, Guo, and
  Li]{hcapo}
Hui-Ze Tan, Xiao-Wen Yang, Hao Chen, Jie-Jing Shao, Yi~Wen, Yuteng Shen,
  Weihong Luo, Xiku Du, Lan-Zhe Guo, and Yu-Feng Li.
\newblock Hindsight credit assignment for long-horizon {LLM} agents.
\newblock \emph{arXiv:2603.08754}, 2026.

\bibitem[Tao et~al.(2026)Tao, Peng, Yao, Ge, Cheng, Wang, Gao, and Li]{trace}
Leitian Tao, Baolin Peng, Wenlin Yao, Tao Ge, Hao Cheng, Mike~Hang Wang,
  Jianfeng Gao, and Sharon Li.
\newblock {TRACE}: Turn-level reward assignment via credit estimation for
  long-horizon agents.
\newblock \emph{arXiv:2607.13988}, 2026.

\bibitem[Tucker et~al.(2018)Tucker, Bhupatiraju, Gu, Turner, Ghahramani, and
  Levine]{tucker2018mirage}
George Tucker, Surya Bhupatiraju, Shixiang Gu, Richard~E. Turner, Zoubin
  Ghahramani, and Sergey Levine.
\newblock The mirage of action-dependent baselines in reinforcement learning.
\newblock In \emph{ICML}, 2018.
\newblock PMLR 80:5015--5024.

\bibitem[Uesato et~al.(2022)Uesato, Kushman, Kumar, Song,
  et~al.]{uesato2022process}
Jonathan Uesato, Nate Kushman, Ramana Kumar, Francis Song, et~al.
\newblock Solving math word problems with process- and outcome-based feedback.
\newblock \emph{arXiv:2211.14275}, 2022.

\bibitem[Wang et~al.(2026)Wang, Dai, Ye, Gan, Yao, Deng, Wu, and Ying]{igpo}
Guoqing Wang, Sunhao Dai, Guangze Ye, Zeyu Gan, Wei Yao, Yong Deng, Xiaofeng
  Wu, and Zhenzhe Ying.
\newblock Information gain-based policy optimization: A simple and effective
  approach for multi-turn search agents.
\newblock In \emph{ICLR}, 2026.
\newblock arXiv:2510.14967.

\bibitem[White and White(2016)]{white2016greedy}
Martha White and Adam White.
\newblock A greedy approach to adapting the trace parameter for temporal
  difference learning.
\newblock \emph{arXiv:1607.00446}, 2016.

\bibitem[Williams(1992)]{williams1992reinforce}
Ronald~J. Williams.
\newblock Simple statistical gradient-following algorithms for connectionist
  reinforcement learning.
\newblock \emph{Machine Learning}, 8:\penalty0 229--256, 1992.

\bibitem[Wu et~al.(2026)Wu, Li, Wen, Zhou, Talwalkar, Yang, Huang, and
  Cai]{regft}
Yangzhen Wu, Shanda Li, Zixin Wen, Xin Zhou, Ameet Talwalkar, Yiming Yang,
  Wenhao Huang, and Tianle Cai.
\newblock Learn hard problems during {RL} with reference guided fine-tuning.
\newblock \emph{arXiv:2603.01223}, 2026.

\bibitem[Xu et~al.(2018)Xu, van Hasselt, and Silver]{xu2018metagradient}
Zhongwen Xu, Hado van Hasselt, and David Silver.
\newblock Meta-gradient reinforcement learning.
\newblock In \emph{NeurIPS}, 2018.
\newblock arXiv:1805.09801.

\bibitem[Yu et~al.(2025)Yu, Zhang, Zhu, Yuan, et~al.]{dapo}
Qiying Yu, Zheng Zhang, Ruofei Zhu, Yufeng Yuan, et~al.
\newblock {DAPO}: An open-source {LLM} reinforcement learning system at scale.
\newblock \emph{arXiv:2503.14476}, 2025.

\bibitem[Yuan et~al.(2026)Yuan, Xu, Wang, Yi, Gao, Zhang, Wang, Yu, and
  Wu]{vpr}
Huining Yuan, Zelai Xu, Huaijie Wang, Xiangmin Yi, Jiaxuan Gao, Xiao-Ping
  Zhang, Yu~Wang, Chao Yu, and Yi~Wu.
\newblock Verifiable process rewards for agentic reasoning.
\newblock \emph{arXiv:2605.10325v1}, 2026.
\newblock Claims cited from v1; later versions revise the oracle-strength
  experiment.

\bibitem[Zhang(2026)]{creditsurvey}
Chenchen Zhang.
\newblock From reasoning to agentic: Credit assignment in reinforcement
  learning for large language models.
\newblock \emph{arXiv preprint arXiv:2604.09459}, 2026.

\bibitem[Zhao et~al.(2025)Zhao, Meterez, Kakade, Pehlevan, Jelassi, and
  Malach]{echochamber}
Rosie Zhao, Alexandru Meterez, Sham Kakade, Cengiz Pehlevan, Samy Jelassi, and
  Eran Malach.
\newblock Echo chamber: {RL} post-training amplifies behaviors learned in
  pretraining.
\newblock \emph{arXiv:2504.07912}, 2025.

\end{thebibliography}
